\pdfoutput=1
\documentclass[11pt]{article}
\usepackage[margin=1in]{geometry}
\usepackage[T1]{fontenc}

\usepackage{algorithm}
\usepackage{algpseudocode}

\usepackage{booktabs}
\usepackage{mathtools}
\usepackage{amssymb,amsthm}

\usepackage[XCharter,vvarbb]{newtx}
\usepackage{lipsum}
\usepackage{physics}
\usepackage{nicefrac}

\usepackage{amsmath,amssymb,amsthm,mathtools}
\usepackage{enumitem}
\usepackage[colorlinks=true,linkcolor=blue,citecolor=magenta,urlcolor=blue]{hyperref}

\usepackage[
  backref=true,
  backend=biber,
  natbib=true,
  style=alphabetic,
  sorting=alphabeticlabel,
  sortcites=true,
  minbibnames=3,
  maxbibnames=999,
  mincitenames=4,
  maxcitenames=4,
  minalphanames=4,
  maxalphanames=4
]{biblatex}

\usepackage[capitalize,nameinlink]{cleveref}

\crefname{claim}{Claim}{Claims}

\usepackage{enumitem}

\DeclareSortingTemplate{alphabeticlabel}{
  \sort[final]{%
    \field{labelalpha} 
  }
  \sort{%
    \field{year}   
  }
  \sort{%
    \field{title}  
  }
}

\newcommand{\sos}{\preceq_{\mathrm{sos}}}
\DeclareMathOperator{\Sym}{Sym}
\usepackage[dvipsnames]{xcolor}
\usepackage{color}
\definecolor{niceRed}{RGB}{190,38,38}
\definecolor{niceYellow}{HTML}{f5b400}
\definecolor{blueGrotto}{HTML}{059DC0}
\definecolor{royalBlue}{HTML}{057DCD}
\definecolor{navyBlue}{HTML}{0B579C}
\definecolor{limeGreen}{HTML}{81B622}
\definecolor{nicePurple}{HTML}{9c27b0}
\definecolor{lightRoyalBlue}{HTML}{def2ff}  
\definecolor{gold}{HTML}{ffa300}

\hypersetup{
  colorlinks = true, 
  urlcolor = {royalBlue},
  linkcolor = {royalBlue},
  citecolor = {royalBlue}
}

\AtBeginRefsection{\GenRefcontextData{sorting=ynt}}
\AtEveryCite{\localrefcontext[sorting=ynt]}
\newtheorem{theorem}{Theorem}[section]
\newtheorem{lemma}[theorem]{Lemma}
\newtheorem{proposition}[theorem]{Proposition}

\theoremstyle{definition}
\newtheorem{definition}[theorem]{Definition}
\newtheorem{claim}[theorem]{Claim}
\newtheorem{claim*}[theorem]{Claim}

\theoremstyle{remark}
\newtheorem{remark}[theorem]{Remark}
\newcommand{\E}{\mathbb E}

\newcommand{\R}{\mathbb R}
\newcommand{\N}{\mathcal N}
\newcommand{\poly}{\mathrm{poly}}

\title{Learning Gaussian Mixture Models using PSD Density Fitting}

\author{
Sitan Chen
\\ Harvard University\\ \textcolor{magenta}{sitan.chen@seas.harvard.edu}
\and
Alkis Kalavasis\\ Harvard University\\ \textcolor{magenta}{alvertos$\_$kalavasis@seas.harvard.edu}
}

\date{\today}
\begin{document}
\maketitle
\begin{abstract}
We study the problems of density evaluation and learning to sample from a mixture of $k$ Gaussian components in $d$ dimensions with unknown means and covariances, without any separation
assumptions on the underlying mixture components.
We give an algorithm that learns a density evaluator from i.i.d. samples drawn from the true Gaussian mixture model (GMM) with minimum weight $\lambda_{\min}$ within accuracy $\varepsilon$ in total variation distance using
\[
d^{\mathrm{poly}(1/\lambda_{\min})\log(1/\varepsilon)} 
\]
runtime. Prior density estimation algorithms, that do not make strong assumptions on the components (like spherical covariances), have either exponential dependence on $d$ or have doubly exponential dependence on the number of components $k$ (even for constant accuracy).  

Our approach combines two ingredients: First, we show that, given a list of Gaussian distributions that contains $k$ elements that coarsely estimate the true components, then for any $i \in [k]$, there is a low-degree polynomial that approximates the square-root of the density ratio between the true $i$-th component and its coarse estimate.
Given this structural result, our algorithm then transforms the search for the coefficients of these polynomials into a positive semi-definite (PSD)  optimization program that can be efficiently solved by maximizing a log-likelihood objective via gradient descent. 

Finally, our estimated density is efficiently samplable, yielding a sampler to the unknown mixture. This gives a faster algorithm for learning to sample general GMMs, improving on prior work of \cite{chen2024learning}. Our framework hence provides a unifying approach for the problems of density evaluation and learning to sample.
\end{abstract}

\section{Introduction}
Learning mixture models has been a fundamental problem in statistics and theoretical computer science (TCS). The algorithmic goal is to take an input independent sample from a high-dimensional mixture and construct a density that fits the observed data. This problem dates back to the seminal work of Pearson for estimating single-dimensional Gaussian mixture models (GMMs) \cite{pearson1894contributions}. From a TCS standpoint, Dasgupta \cite{dasgupta1999learning} initiated the study of high-dimensional Gaussian mixtures. Since then, an important line of research has introduced various techniques in designing computationally efficient algorithms for learning GMMs. Classical examples include the celebrated method of moments~\cite{kalai2010efficiently,moitra2010settling,belkin2010polynomial}, the sum-of-squares toolbox \cite{bakshi2020outlier,bakshi2022robustly,hopkins2018mixture,kothari_better_2017,kothari2018robust,karmalkar_list-decodable_2019,raghavendra_list_2019}, tensor decompositions \cite{hsu2013learning}, and spectral methods \cite{vempala2002spectral,kannan2005spectral,achlioptas2005spectral}.

The main goal of this work is to introduce a new algorithm for learning Gaussian mixtures. To set up the stage, a Gaussian mixture model is a probability distribution in $d$ dimensions of the form
\[
 \mathcal M = \sum_{i=1}^k\lambda_i\N(\mu_i,Q_i),
 \qquad \lambda_i>0,\qquad \sum_{i=1}^k\lambda_i=1.
\]
The number of components is $k$, the weights of the mixture are $\lambda_1,...,\lambda_k$ and $(\mu_i, Q_i)_{i \in [k]}$ are the means and covariances of the components. We are interested in the following two algorithmic tasks \cite{kearns1994learnability}:
\begin{definition}
[Density Evaluation]
Let $\mathcal P$ be a class of densities on $\R^d$. An algorithm $\mathcal A$ is a density evaluator for $\mathcal P$ if for any $\epsilon,\delta \in (0,1)$ and $p^\star \in \mathcal P$, the algorithm uses $n$ i.i.d. samples from $p^\star$ and computes an evaluator $\widehat p : \R^d \to [0,\infty)$ such that $\int \widehat p(x) d x = 1$ and $\mathrm{TV}(\widehat p, p^\star) \leq \epsilon$ with  probability at least $1-\delta$ over the training set and the internal randomness of $\mathcal A$.
\end{definition}
We are interested in the sample complexity $n$ of density estimation for the class of Gaussian mixture model as well as the runtime of the algorithm $\mathcal A$ (which corresponds to the time both in terms of training as well as inference). Similarly, we can define the task of sample generation, which in general is not computationally equivalent to density evaluation \cite{chewi2025ddpm,kearns1994learnability,naor1996evaluation,risteski2026computational}.

\begin{definition}
[Learning to Sample]
Let $\mathcal P$ be a class of densities on $\R^d$. 
Let $m = \poly(d)$.
An algorithm $\mathcal A$ learns to sample $\mathcal P$ if for any $\epsilon,\delta \in (0,1)$ and $p^\star \in \mathcal P$, the algorithm uses $n$ i.i.d. samples $S$ from $p^\star$ and computes a generator $\widehat p_S : \R^m \to \Delta(\R^d)$ whose output distribution conditioned on its input $\widehat p_{S,W}$ satisfies $\mathrm{TV}(\widehat p_{S,W}, p^\star) \leq \epsilon$ with  probability at least $1-\delta$ over the training set and the random bits $W \in \R^m$ provided to algorithm $\mathcal A$. 
\end{definition}

{Here, we measure distributional distance \emph{conditional on the training set $S$} and the bits $W$ (the algorithm still has internal randomness to induce a distribution on $\R^d)$; in this way, the learner cannot simply repeat training examples}. See also discussions in e.g., \cite{risteski2026computational}. Before presenting our results, let us discuss existing algorithmic approaches for the two problems regarding GMMs.
 
\paragraph{Density Evaluation} 
The sample complexity of estimating the density of $k$ $d$-dimensional Gaussians {was} {settled by} the work of \citet*{ashtiani2018nearly} {which} showed that $\widetilde{\Theta}(\frac{k d^2}{\epsilon^2})$ samples are both necessary and sufficient. The computational complexity of the problem is still far from well-understood. Virtually, all known algorithms for the density estimation problem require time $d^{g(k)}(\frac{1}{\epsilon})^{f(k)}$ for $\max\{g(k),f(k)\} \geq k$ {and, in fact, without further assumptions $f(k)\geq \Omega(k^{k^2})$} (or require exponential in $d$ computation) (see \cite{chen2024learning} for further discussion). 

When the covariance matrix is arbitrary and the number of components $k$ is constant, the breakthrough results of \citet{kalai2010efficiently}, \citet{moitra2010settling}, and \citet{belkin2010polynomial} provided a polynomial-time density estimation algorithm for Gaussian mixtures. 
The case where $k$ is not a constant, is studied by an important line of works \cite{feldman2006pac,moitra2010settling,kalai2010efficiently,belkin2010polynomial,bakshi2022robustly} culminating in the state-of-the-art $(\frac{d}{\epsilon})^k\, (\frac{1}{\epsilon})^{k^{k^2}}$-time algorithm by \citet*{bakshi2022robustly}.
{This} runtime scales polynomially in $d$ and $\epsilon$ for constant $k$ but otherwise has a doubly exponential {dependence on} the number of components $k$. 
The algorithm is a result of a series of works in the method of moments and sum-of-squares (SoS)
\cite{DiakonikolasKane2023,kalai2010efficiently,moitra2010settling,hopkins2018mixture,bakshi2020outlier,diakonikolas2020robustly,liu2022clustering,liu2022learning,buhai2023beyond,anderson2024dimension,liu2021settling}. The above results mean that for the general class of well-conditioned GMMs, the fastest algorithm for constant accuracy $\epsilon$ is doubly exponential in $k$. Hence, when the number of components is large enough, say $k = \Omega(\sqrt{\log d})$, the fastest density estimation algorithm is the statistical method of \cite{ashtiani2018nearly}, even for constant accuracy.

\paragraph{Learning to Sample} Inspired by recent advances in diffusion models \cite{chen2022sampling,chen2023improved,chen2023ode}, many works have considered the algorithmic task of score function estimation as a way to learn GMMs  \cite{shah2023learning,chen2024learning,gatmiry2024learning,chewi2025ddpm}. The state-of-the-art algorithm for well-conditioned\footnote{These are a sub-family of GMMs with bounds on the condition number of the covariances; see \Cref{def:well}.} Gaussian mixtures has runtime $d^{\poly(k,1/\epsilon)}$, thanks to the score estimation algorithm of \citet{chen2024learning}. However, this method is limited to learning to sample and does not seem extendable to density evaluation, as already discussed in the work of \citet{chewi2025ddpm}.

Two questions that arising from the above lines of work are:
\begin{enumerate}
    \item From the standpoint of SoS methods and density evaluation, can we improve over the doubly exponential dependence on $k$ of moment-based methods for density estimation?

    \item From the viewpoint of generative modeling, is there a method that matches or even beats diffusion models in learning to sample GMMs?
\end{enumerate}
Moreover, we note that the two tasks use very different algorithmic techniques.
The main contribution of this work is a new unifying algorithmic framework that answers both questions affirmatively and works for both tasks. We present our results below.

\subsection{The main result}
Our main result is the following algorithm for general GMMs: 
\begin{theorem}
\label{gmm}
    Let $\mathcal M=\sum_{i=1}^k\lambda_i\N(\mu_i,Q_i)$ be a mixture in $\R^d$ satisfying $ \lambda_i\geq\lambda_{\min} > 0$ and $Q_i \succ 0$.
For every $\varepsilon,\delta\in(0,1/2)$, there is an algorithm that, with probability at least $1-\delta$, uses $n$ i.i.d. samples from $\mathcal M$ and computes an efficiently samplable density estimator $\widehat{\mathcal M}$ satisfying
$
 \mathrm{TV}(\mathcal M,\widehat{\mathcal M})\leq\varepsilon.
$
The number of samples and the running time are at most
\[
\mathrm{poly}(d)^{\poly(1/\lambda_{\min})\log(1/\epsilon)}
\poly\log(1/\delta)\,.
\]
\end{theorem}

We believe that it is interesting that our algorithmic approach can be used to solve \emph{both} the density evaluation as well as the learning to sample problems. In the regime where $\lambda_{\min} = \poly(1/k)$ and $\delta$ is constant, we get a running time of order $\poly(d)^{\poly(k)\log(1/\varepsilon)}$. For constant $\epsilon,$ this algorithm improves the best-known algorithms (in a wide range of parameters) for general GMM density estimation which have a doubly-exponential dependence on $k$. The proof of this result appears in \Cref{sec:condition-number}, but we refer to \Cref{sec:overview} for an exposition of the ideas. As a remark, we mention that the work of \citet*{bakshi2022robustly} achieves the runtime $d^{O(k)} (1/\varepsilon)^{{k}^{k^2}}$, without depending on $\lambda_{\min}$ (components with very small coefficient can be dropped from the mixture with a small TV penalty and the authors further design some partial clustering algorithms to handle $\lambda_{\min}$). However, we believe that the regime $\lambda_{\min} = \poly(1/k)$ is sufficiently interesting for algorithm design and did not pursue further refinements\footnote{We mention that many works study this regime in the case where the covariance matrix is unknown but fixed across components which are potentially well-separated (Gaussian parallel pancakes) \cite{buhai2023beyond,anderson2024dimension,diakonikolas2025learning}.}.

\subsection{Our results under well-conditionedness}

We are particularly interested in a very general sub-class of GMMs, which we call \emph{well-conditioned} Gaussian mixture models, which is defined as follows:
\begin{definition}
[Well-conditioned GMMs]
\label{def:well}
Fix $0 < \alpha \leq 1 \leq \beta$ and $\lambda_{\min} > 0$.
The mixture model $\mathcal M = \sum_{i=1}^k\lambda_i\N(\mu_i,Q_i)$ is well-conditioned if
\[
 \lambda_i\geq\lambda_{\min},\qquad
 \alpha I_d\preceq Q_i\preceq\beta I_d.
\]
\end{definition}
  One of our motivations for studying this sub-family is that, while \Cref{gmm} achieves a state-of-the-art time for many accuracy choices, the dependence on $1/\lambda_{\min}$ is quite large. Hence, in this section, we will focus on this general family of GMMs which can yield better bounds in the exponent of the running time.
 For the problems of density evaluation/sample generation for well-conditioned GMMs, our result reads as follows.
\begin{theorem}
\label{thm:gmm}
Fix $0 < \alpha \leq 1 \leq \beta$ and $\lambda_{\min}, R>0$.
Let $\mathcal M = \sum_{i=1}^k\lambda_i\N(\mu_i,Q_i)$ be a well-conditioned mixture in $\R^d$ with parameters $\lambda_{\min}, \alpha,\beta$.
For every $\varepsilon,\delta\in(0,1/2)$, there is an algorithm that, with probability at least $1-\delta$, uses $n$ i.i.d. samples from $\mathcal M$ and computes an efficiently samplable density estimator $\widehat{\mathcal M}$ satisfying
$
 \mathrm{TV}(\mathcal M,\widehat{\mathcal M})\leq \varepsilon.
$
The number of samples and the running time are at most
\[
\poly(d)^{
 \frac{\beta}{\alpha}\log\frac1\varepsilon
 ~+~\frac{\beta^3}{\alpha^3} \log^2(1/\lambda_{\min})
}
 \poly \log(1/\delta).
\]
\end{theorem}
The running time of our algorithm is $\poly(d)^{\log^2(k) + \log(1/\epsilon)}$ in the regime where $\lambda_{\min} = \poly(1/k)$ and $\beta/\alpha,\delta = O(1)$. Note that we get a quasi-polynomial algorithm even when $\epsilon = \poly(1/d)$.
We mention that our density evaluator can also efficiently lead to a sampling algorithm for $\mathcal M$, which is based on rejection sampling and appears in \Cref{sec:sampling}. Hence, we can also get an algorithm for learning to sample well-conditioned GMMs, improving on the algorithm of \cite{chen2024learning} in multiple aspects (we get a faster algorithm with less assumptions since prior work required well-conditioned GMMs to also satisfy that $\|\mu_i\| + \|Q_i - I_d\|_F \leq R)$.

Moreover, we mention that our algorithm almost matches the known SQ lower bounds. In particular, the construction of \citet[Corollary 8]{diakonikolas2023sq} gives a well-conditioned instance with common covariance and minimum weight $\geq 0.99/k$ with the following properties: If the mean separation is $\Delta = k^\eta$, then any SQ algorithm achieving total-variation error below $1/4$ must either make $2^{d^{\Omega(1)}}$ queries or use a query with tolerance at most $\tau \leq d^{-\Omega(1/\eta)} \exp^{O(k^{2\eta})}$ for some parameter regime coupling $(d,k,\eta)$. Now if we tune $\Delta = C \frac{\log k}{\log \log k}$ for a large constant $C$, gives $1/\eta = \Theta(\log k/ \log \log k)$ and one can check that it satisfies the parameter regime of $(d,k,\eta)$ by taking sufficiently large $k$ and $d \geq k$. This gives query accuracy at most $d^{-\Omega(\log k/\log \log k)}$. Moreover, the constructed instance is well-conditioned with $\alpha, \beta =  O(1)$ by \cite[Proposition 9]{diakonikolas2023sq}. Hence, there is an SQ lower bound of order $d^{\Omega(\log k/\log \log k)}$.

\subsection{Paper Organization}
In the technical overview and the main body of the paper, we present in detail how to design the algorithm that works for well-conditioned GMMs and proves \Cref{thm:gmm}. In \Cref{sec:sampling}, we prove how to sample efficiently from the density estimator that we design. In \Cref{sec:condition-number}, we show how to drop the need for well-conditionedness in the GMMs using tools from list-decodable learning, which implies \Cref{gmm} (which has slightly worse running time where the well-conditionedness parameters are constants). In \Cref{experiment}, we run numerical simulations for our algorithm compared to EM.

\subsection{Technical overview}\label{sec:overview}
\begin{figure}[!ht]
    \centering
    \includegraphics[width=0.7\linewidth]{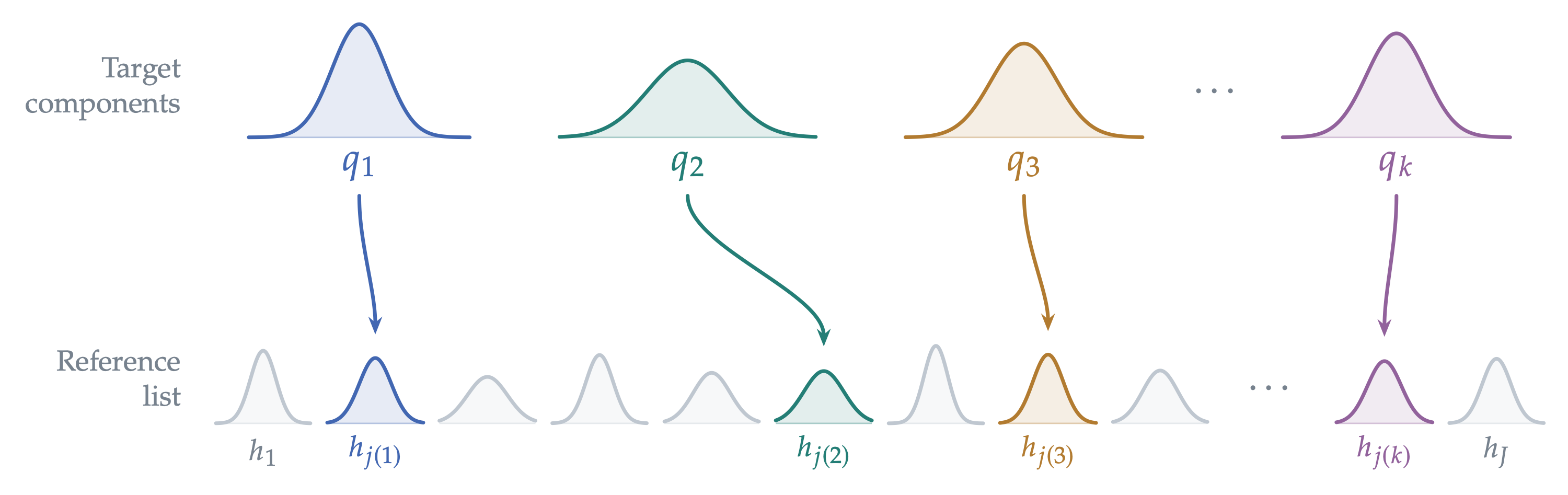}
    \caption{Visualization of the output of the routine computing a list of crude estimations.}
    \label{fig:list}
\end{figure}

For the technical overview, let us assume for simplicity that the target instance is well-conditioned, as in \Cref{def:well}.
Let $\mathcal M = \sum_{i=1}^k\lambda_iq_i$, where $q_i=\N(\mu_i,Q_i)$ is the target GMM that is well-conditioned with parameters $\alpha,\beta,R, \lambda_{\min}$.
Our starting point is any algorithm that gets samples from $\mathcal M$ and returns a list of Gaussian reference densities of size $J$ with the property that
\[
\forall~ i \in [k], ~\exists~ j(i) \in [J] : \|\mu_i - \nu_{j(i)}\| \leq v_\mu, ~~ \| Q_i - S_{j(i)} \|_F \leq v_Q
\]
where $\mathcal N(\mu_i, Q_i)$ is one of the true target densities and $\mathcal N(\nu_j, S_j)$ is one of the densities in the list. Here $v_\mu, v_Q$ are some desired crude estimation parameters. We refer to \Cref{fig:list} for intuition. This is essentially a crude list-decodable learning algorithm. For instance, under the well-conditioned assumption for the GMM,
\cite{chen2024learning} obtain a list of $J \approx (R/\sqrt{\beta})^{O(k^2)} d^{O(k)}$ known Gaussian reference densities $h_j=\N(\nu_j,S_j)$ such that every component $q_i$ has a reference $h_{j(i)}$ with \emph{bounded Euclidean mean error} and \emph{Frobenius covariance error.} Apart from this algorithm, the works of \cite{ivkov2022list,kothari_better_2017} provide list-decodable algorithms based on sum-of-squares that can be used to get the aforementioned reference list.

The upcoming technical overview assumes access to such a reference list and bounds on its approximation errors. Note that the algorithm crucially does not know the matching from $i$ to $j(i)$. Given this list, our algorithm relies on the following steps.

\paragraph{Step 1: Existence of a polynomial approximation}
Fix a component $q_i$ and a matching reference $h_{j(i)}$. We will  use a low-degree polynomial in order to approximate the square-root density ratio
\[
 f_i(x)=\sqrt{\frac{q_i(x)}{h_{j(i)}(x)}}
\]
in $L^2(h_{j(i)})$. The choice of the square root is useful for two reasons. First, $\|f_i\|_{L^2(h_{j(i)})}=1$, so its approximation is naturally expressed in the orthonormal Hermite basis associated with the reference. Second, squaring the approximation produces a natural way to express the target component $q_i$ since $q_i(x) = h_{j(i)}(x) \cdot f_i(x)^2 \approx_{L^2(h_{j(i)})} h_{j(i)} \cdot P^2(x)$, where $P$ is the low-degree polynomial. For intuition, we refer to \Cref{fig:placeholder}. In particular, we prove the following:

\begin{figure}[!ht]
    \centering
\includegraphics[width=0.77\linewidth]{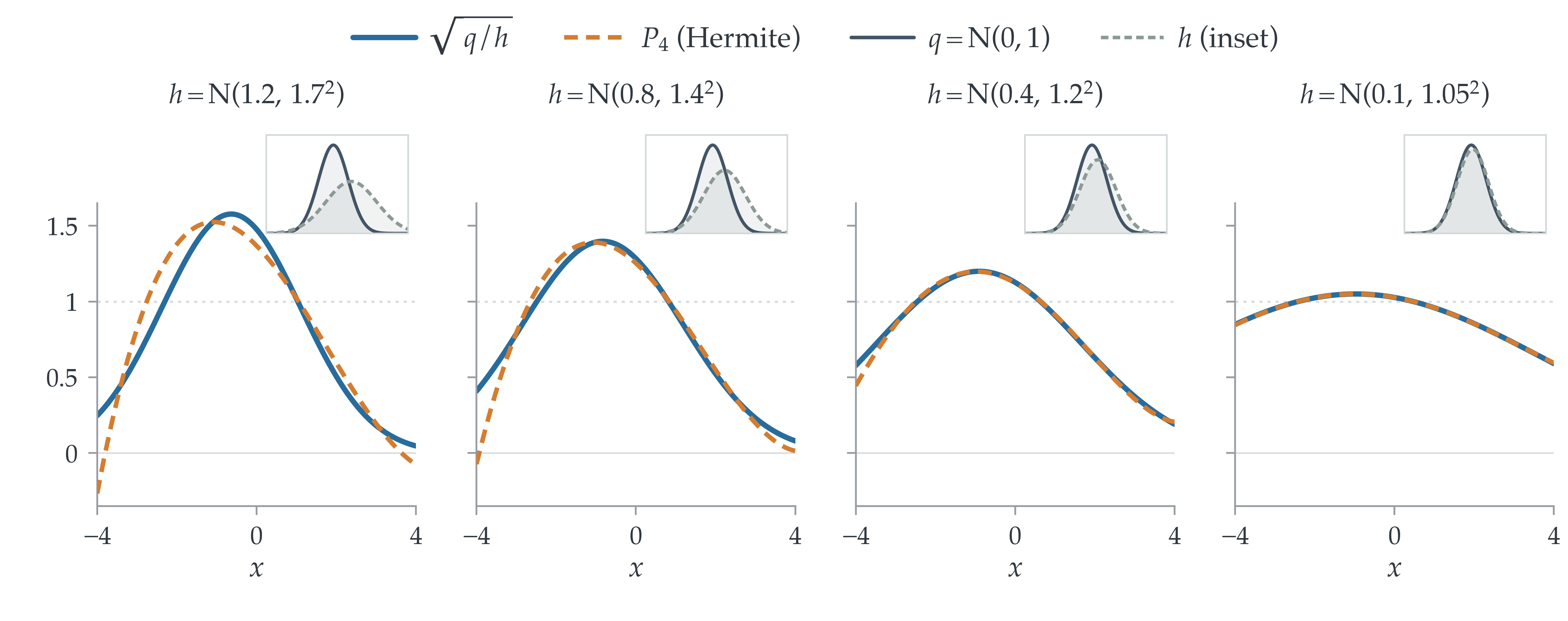}
    \caption{Illustration of polynomial approximation with $q = \mathcal N(0,I)$ and $h$ being an improving crude estimation of $q$ from left to right. Observe that the polynomial approximation improves from left to right.}
    \label{fig:placeholder}
\end{figure}

\begin{lemma}
\label{lem:root}
Let $q=\N(\mu,Q)$ and $h=\N(\nu,S)$, with
\[
 \alpha I_d\preceq Q,S\preceq\beta I_d,
 \qquad \left\|\mu-\nu\right\|\leq v_\mu,
 \qquad \left\|Q-S\right\|_F\leq v_Q.
\]
For every integer $D\geq0$, there is a polynomial $P_D$ of degree at most $D$ such that
\[
 \E_{h}\left(P_D-\sqrt{q/h}\right)^2
 \leq\exp\left(\frac5{16} \left(\frac{v_Q}{\alpha}\right)^2+\frac{v^2_\mu}{6\beta}
                       - \alpha \frac{D+1}{3\beta}\right).
\]
\end{lemma}
Hence, if we want to make the polynomial approximation of order $\epsilon_0^2$, it suffices to use a polynomial of degree
$D = O(\beta/\alpha) \cdot O(\log(1/\epsilon_0) + (v_Q/\alpha)^2 + v_\mu^2/\beta)$. \Cref{lem:root} shows that, for any $\epsilon_0 \in(0,1)$, there is a polynomial $P_i$ of degree
\[
 D=O(\poly(\beta/\alpha, v_Q, v_\mu) \log(1/\epsilon_0))
\]
such that
\[
 \left\|P_i-\sqrt{q_i/h_{j(i)}}\right\|_{L^2(h_{j(i)})}\leq \epsilon_0.
\]
We remark that the above result needs that the eigenvalues of $Q$ and $S$ both lie in $[\alpha,\beta]$, i.e., it seems only applicable for well-conditioned mixtures. We can weaken this requirement in order to get a similar structural result for general mixtures, but we postpone this for \Cref{sec:condition-number}. 
We believe that this polynomial approximation result is interesting because density ratios can in general become very large. To build some intuition on this, note that the regions of space where
$h_j$ becomes very small (making the ratio very large) are penalized less since we also take expectation over $h_j$. Also, the square root is important: it makes the target function square-integrable since $\|f_i\|^2_{L^2(h_j)} = 1$ (while the simple density ratio may explode). More crucially, it allows us to turn the approximation into a non-negative PSD density, as follows.

\paragraph{Step 2: Turning the polynomial into a density}
Given the polynomial $P_i$ that approximates the square-root density ratio $f_i(x)$, we can consider the the normalized polynomial (which goes back to classical work in statistics, e.g., \cite{gallant1987semi,gallant1990snp})
\[
 p_i(x)=\frac{h_{j(i)}(x)P_i(x)^2}
                  {\mathbb E_{h_{j(i)}}P_i^2}\,.
\]
This normalized polynomial has some interesting properties.
First, it is a valid probability density function.
Second, by the polynomial approximation, it is close to the component $q_i$ in \emph{Hellinger distance}. In particular,
    \[
    H^2(q_i,p_i) = \int (\sqrt{q_i} - \sqrt{p_i})^2 dx \leq 2\epsilon_0^2\,.
    \]
    This is formalized in \Cref{lem:rootdensity}.
Consequently, using Jensen's inequality, the mixture $p^\star = \sum_i \lambda_i p_i$ satisfies $H^2(\mathcal M, p^\star )\leq 2\epsilon_0^2$. 

This step proves the existence of a good density approximation in Hellinger distance. However, its coefficients depend on the unknown component parameters. The next step is to find these coefficients efficiently.

\paragraph{Step 3: A positive-semidefinite representation}
For each reference $h_j = \mathcal N(v_j, S_j)$, let $v_j(x)\in\mathbb R^m$ be the vector of its normalized\footnote{That is for a sample $x$, we compute $y = S_j^{-1/2}(x-v_j)$ and then evaluate each probabilist's Hermite polynomial at $y$.} Hermite polynomials of total degree at most $D$ (where $D$ is the degree of the approximating polynomial), where
\[
 m=\binom{d+D}{D},\qquad
 \mathbb E_{h_j}[v_j v_j^\top ]=I_m.
\]
Note that these feature vectors are known and can be evaluated at any point. 
Let us write $P_i(x)=c_i^\top v_{j(i)}(x)$, where $c_i$ are the coefficients that make the polynomial approximation of the $i$-th square root density ratio small ($i \in [k]$). 
The key observation is that in our constructed density of Step 2 we use \emph{the square of $P_i$.} In particular, we have that the normalized polynomial can be written as 
\[
 p_i(x) = \frac{h_{j(i)}(x) P_i(x)^2}{\E_{h_{j(i)}} P_i^2} = 
 h_{j(i)}(x)v_{j(i)}(x)^\top
          \frac{c_ic_i^\top}{\|c_i\|^2}v_{j(i)}(x).
\]
We remark that for the denominator we used
orthonormality of Hermite polynomials. Thus our normalized polynomial can be represented by a \emph{positive-semidefinite matrix of trace one} (since both $h_{j(i)}$ and $v_j$ are known). This representation idea is related to and inspired by the 
works of \cite{marteau2020non,rudi2021psd,marteau2022sampling} on PSD models. This suggests the  class of densities, parametrized by $A = (A_1,...,A_J)$,
\[
 r_A(x)=\sum_{j=1}^J h_j(x)v_j(x)^\top A_jv_j(x),
 \qquad A_j\succeq0,\qquad \sum_{j=1}^J\operatorname{tr}(A_j) = 1.
\]
Here $J$ is the size of the crude list of reference densities.
Every density $r_A$ integrates to 1  since $\sum_j\operatorname{tr}(A_j) = 1$. Moreover, the unknown $p^\star$ that is $2\epsilon$-close in Hellinger distance to the true mixture $\mathcal M$ belongs to this class by setting
\[
 A_j^\star = \sum_{i:j(i)=j}\lambda_i
                  \frac{c_ic_i^\top}{\|c_i\|^2}.
\]

The purpose of the matrix representation is to make the optimization problem convex, since we optimize over all feasible PSD matrices
\[
 \mathcal A=
 \left\{(A_1,\ldots,A_J):
 A_j\succeq0,\quad
 \sum_{j=1}^J\tr(A_j)=1\right\}.
\]

\paragraph{Step 4: Learning by likelihood maximization}
We next fit the matrices using independent samples from the target density $\mathcal M$. Let us write the optimization problem given i.i.d. samples $X_1,...,X_n \sim \mathcal M$ as
\[
\min_{A \in \mathcal A} - \frac{1}{n} \sum_{i=1}^n \log r_A(x_i) \equiv 
- \frac{1}{n} \sum_{i=1}^n \log (\sum_{j=1}^J h_j(x_i) v_j(x_i)^\top A_j v_j(x_i)).
\]
Even if the above program seems to be feasible thanks to convexity (note that $r_A$ is affine in $A$ and $\mathcal A$ is convex), we yet have to deal with two separate new issues:
\begin{enumerate}
    \item The first challenge is that the optimal matrices $(A_j^\star)_j$ that we discussed above give us a model $p^\star$ that approximates $\mathcal M$ in Hellinger distance. It is not immediate why this corresponds to a small KL divergence bound, i.e., why maximizing log-likelihood would lead to such a set of good matrices.  
    
    \item The second challenge is that for some matrices $A \in \mathcal A$, the objective becomes unbounded. This will be an issue since our goal is to guarantee the quality of the empirical solution via uniform convergence.
\end{enumerate} 
To handle these issues, we will slightly modify our family of densities to ensure that the above challenges go away. 
Here, let us recall that $J$ is the size of the crude list and $m$ is $\binom{d+D}{D}$, i.e., the number of the elements of the Hermite basis.
We define the auxiliary probability densities
\[
 h_A(x)=\sum_{j=1}^J\operatorname{tr}(A_j)h_j(x),
 \qquad
 b(x)=\frac{1}{Jm}\sum_{j=1}^Jh_j(x)\|v_j(x)\|^2,
\]
and consider the density that is a mixture of $r_A, h_A$ and $b$:
\[
 q_A(x)=(1-2\gamma)r_A(x)+\gamma h_A(x)+\gamma b(x),
 \qquad 0<\gamma<1/4.
\]
The reader should think of $\gamma$ as (a polynomial of the) the target accuracy.
The two added $\gamma$ corrections in the mixture, since $\gamma$ is small, will help us resolve the above two issues while not affecting the key component which has weight $1-2\gamma$. 
The key result that we prove is the following lemma.
\begin{lemma}
Assume that $A^\star \in \mathcal A$ is such that $H^2(\mathcal M, r_{A^\star}) \leq 2 \epsilon_0^2$ and $\mathrm{tr}(A_j^\star) = \sum_{i : j(i) = j} \lambda_i$ for all $j \in [J]$. Then it holds that
    \[
 \operatorname{KL}(\mathcal M \parallel q_{A^*})
 \lesssim 
 \gamma + \log(1/\gamma) \cdot \epsilon_0^2 + \epsilon_0 \cdot \poly(\beta/\alpha, v_Q, v_\mu).
\]
\end{lemma}

If the desired accuracy for total variation is $\epsilon$, then it suffices to take
\[
\gamma = O(\epsilon^2) ~~~ \mathrm{and} ~~~ \epsilon_0 = O(\epsilon^2/\poly(\beta/\alpha, v_Q, v_\mu))\,.
\]
Recall that $\epsilon_0$ corresponds to the polynomial approximation error and we can control it.
Given the above result, the algorithm analysis is almost complete since we can run projected gradient descent on the empirical log-likelihood
\[
\min_{A \in \mathcal A} - \frac{1}{n} \sum_{i=1}^n \log (q_A(x_i)/b(x_i))
\]
and get a good estimate $\widehat A \in \mathcal A$.
Note that $b$ is independent of $A$ and simply makes the loss function objective between $[-\log(Jm), \log(1/\gamma)]$.
We mention that there are many details in making the above overview formal. We believe that two points are worth-mentioning in more detail.

\paragraph{How to prove the polynomial approximation}
The starting point of our analysis is the existence of a low-degree polynomial that approximates the Gaussian density ratio $\sqrt{q/h}$ in $L^2(h)$. We will now give some intuition about the proof. Assume that $q = \mathcal N(\mu, Q)$ and $h = \mathcal N(\nu, S)$. We first transform $h$ to be the standard Gaussian $\phi_d$ by taking $y = S^{-1/2} (x- \nu)$. This makes $q$ to become $\mathcal N(\mu', Q')$, which remains well-conditioned (with slightly different parameters blown up by $1/\alpha)$. Hence, our goal is to approximate
\[
 f(y)
 = \sqrt{q(y)/\phi_d(y)} = 
 \det(Q')^{-1/4}
 \exp\left(
 -\frac14(y-\mu')^\top(Q')^{-1}(y-\mu')
 +\frac14\|y\|^2
 \right).
\]
 Let $\{H_\xi\}_{\xi\in\mathbb N_0^d}$ be the orthonormal Hermite
basis of $L^2(\varphi_d)$, and write the expansion of $f$ as
\[
 f=\sum_{\xi \in \mathbb N_0^d} c_\xi H_\xi,
 \qquad
 c_\xi=\E_{\varphi_d}[fH_\xi].
\]
Our goal is to control the tail of the  Hermite expansion in order to truncate at degree $D$. This is proved in a pair of claims:

\begin{claim}
Let
$
 \widetilde P_D=\sum_{|\xi|\leq D}c_\xi H_\xi.
$
For every $\rho>1$ with
$S_\rho = \sum_\xi\rho^{|\xi|}c_\xi^2<\infty$, we have that
\[
 \|f-\widetilde P_D\|_{L^2(\varphi_d)}^2
 =
 \sum_{|\xi | > D} c_\xi^2 
 \leq
 \rho^{-(D+1)}S_\rho.
\]
\end{claim}
Here $|\xi| = \xi_1+ ....+\xi_d$ is the total degree.
The last inequality can be proved by applying Markov's inequality on the distribution $(c_\xi^2)_{\xi}$. Then, we have to pick $\rho$ so that the term $S_\rho$ is bounded. 
\begin{claim}
If $\rho = 1 + \frac{1}{2\kappa}$ with $\kappa = \beta/\alpha$, then
\[
 \log S_\rho
 =
 -\frac12\log\det(I_d-\eta W)
 +
 \frac 1{4\kappa}\,(\mu')^\top
 \bigl(2I_d-\frac{1}{2\kappa}(Q'-I_d)\bigr)^{-1}\mu'.
\]
with $W = (Q'-I_d)(Q')^{-1}(Q'-I_d)$ and $\eta = (\rho^2-1)/4$.
\end{claim}
The proof follows by bounding these two terms using the crude estimation bounds. If we manage to do this, then we have a bound on $S_\rho$ and consequently we can control the
tail $\sum_{|\xi| > D} c_\xi^2$.
We refer to \Cref{sec:hermite} for details and the proofs of the claims. To provide some intution, it is instructive to take $Q' = I_d$. Then $S_\rho$ is equal to $\exp(\frac{\rho-1}{4} \|\mu'\|^2)$. This has a concrete intuition: moving the target Gaussian farther from the reference shifts its Hermite mass toward higher degrees on the scale $\|\mu'\|^2$. The above formula is more general and handles changes in the covariance as well. Another useful intuition is that since we want to control $S_\rho$, it suffices to argue about the tail behavior of $c_\xi$; these coefficients, since they encode the ratio function $f$, are functions of the errors $v_\mu$ and $v_Q$. It turns out by the above arguments that larger errors indeed make $S_\rho$ larger and this dependence grows exponentially fast.
Finally, note that eventually what we prove is that $\log S_\rho \lesssim_{\kappa} \|Q' - I_d\|_F^2 + \|\mu'\|^2$, which yields the linear dependence of the degree on $v_\mu^2, v_Q^2$.

\begin{figure}[!ht]
    \centering
    \includegraphics[width=0.8\linewidth]{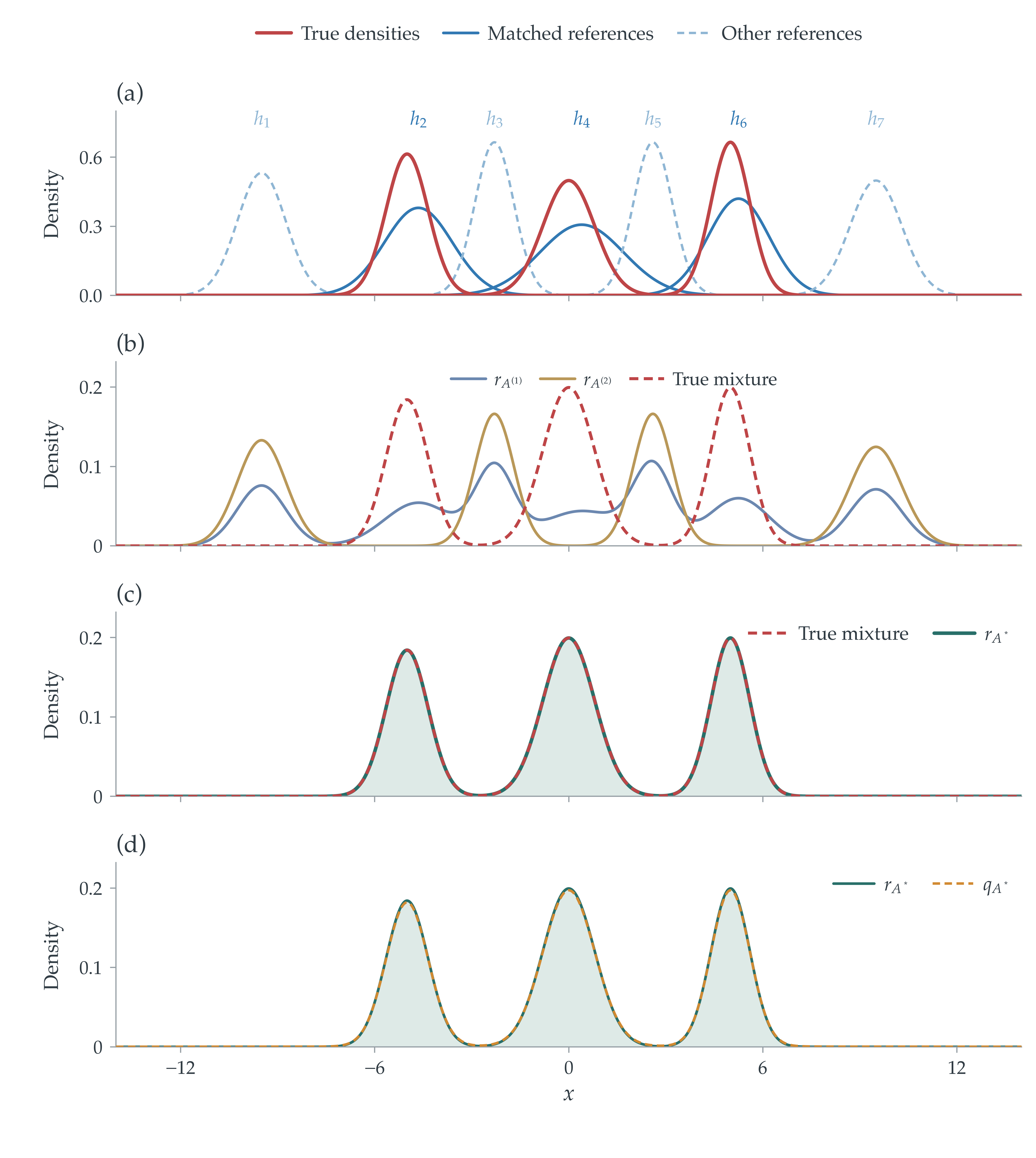}
     \caption{(a) The true mixture consists of the red densities. The blue densities $h_2,h_4,h_6$ correspond to the crude estimates of the red components. The other blue dotted components are other elements in the list. (b) Two examples of densities $r_{A} = \sum_{j=1}^J h_j v_j^\top A_j v_j$ for some choices of PSD matrices $(A_1,...,A_7)$. (c) An accurate choice of matrices $(A^\star_1,...,A^\star_7)$ that fits the true density. (d) Adding the auxiliary densities with total mass $2\gamma$ in order to get $q_{A^\star}$ does not perturb too much the already accurate $r_{A^\star}$.}
    \label{fig:placeholder}
\end{figure}

\begin{remark}[Why approximate the square root of the density ratio?]
Even for two well-conditioned Gaussians in one dimension, the
density ratio $r=q/h$ can have infinite $L^2(h)$ distance from
every polynomial. (e.g., take $h=\mathcal N(0,1)$ and
$q=\mathcal N(0,2)$.)
Taking the square root always resolves this issue, since
$\|\sqrt{q/h}\|_{L^2(h)}^2=\int q(x)\,dx=1$.
While square integrability implies that there exists a Hermite approximation to arbitrary accuracy, it has no quantitative guarantee on the degree required. To see an intuition on why the coefficients decay geometrically, let $q=\mathcal N(0,\lambda)$ with
$\lambda>0$, and $h=\mathcal N(0,1)$. The density proportional
to $\sqrt{qh}$ is Gaussian with variance
$2\lambda/(1+\lambda)$. Hence, writing $C=\int\sqrt{qh}$ and
letting $H_j$ denote the orthonormal Hermite polynomials under $h$,
the Hermite generating function gives
\[
    \mathbb E_h[\sqrt{q/h}\,H_{2j}]
    = C\,\frac{\sqrt{(2j)!}}{2^j j!}
      \left(\frac{\lambda-1}{\lambda+1}\right)^j,
\]
and all odd coefficients vanish. The geometric factor has absolute
value strictly less than one for every $\lambda>0$. In particular,
when $\lambda=2$, the coefficients decay as $O(3^{-j})$ even though
the original ratio is not square-integrable.
\end{remark}

\paragraph{How to prove the existence of a good solution}
The key point of our analysis is to argue that we can find a good solution $A^\star \in \mathcal A$ in terms of KL divergence (we have already discussed that there is a good solution in Hellinger distance).
Recall that our densities are of the form 
\[
 q_A(x)=(1-2\gamma)r_A(x)+\gamma h_A(x)+\gamma b(x).
\]
Let us set 
for each $j\in[J]$, set
\[
 A_j^\star
 =
 \sum_{i:j(i)=j}\lambda_i
 \frac{c_ic_i^\top}{\|c_i\|^2}.
\]
Here, $c_i$ are the actual coefficients of the polynomial we use to fit the density ratio. Also, the matrices that are not in the matching are set to 0. This choice induces a density $q_{A^\star}$. Some key remarks are in order: 
\begin{enumerate}
    \item From the polynomial approximation result, it follows that $H^2(\mathcal M, r_{A^\star}) \leq O(\epsilon_0^2)$

    \item The challenge is that small Hellinger distance does not imply small KL loss. Our key lemma shows however that under an additional condition, we can guarantee small KL loss for $q_{A^\star}$.
\end{enumerate}
The key observation is that we can control the loss 
\[
\|\log(\mathcal M/ h_{A^\star})\|_{L^2(\mathcal M)} \leq L
\]
using the crude estimation guarantees. In particular, we claim that
\begin{claim}
    It holds that
    \[
    \mathrm{KL}(\mathcal M \parallel q_{A^\star}) 
    \lesssim 
    \gamma + \log(1/\gamma) H^2(\mathcal M, r_{A^\star}) + H(\mathcal M, r_{A^\star})  \cdot L.
    \]\label{claim:KL}
\end{claim}
Hence, if the desired accuracy is $\epsilon$, we can take $\gamma = O(\epsilon^2)$ and $\epsilon_0 = \epsilon^2/L$. This is possible  thanks to the polynomial approximation step. Since both losses that bounded, we can guarantee that KL is controlled. The details appear in \Cref{subsec:good-solution}.

\paragraph{A proof sketch of \Cref{claim:KL}} 
Let us write $q_A = (1-2\gamma) r_A + \gamma h_A + \gamma b$. Assume that $H^2$ is a bound on the Hellinger distance between $\mathcal M$ and $r_A$. We will first understand how close $r_A$ is to the target $\mathcal M$. 

Polynomial approximation in terms of the square-root density ratio supplies with a choice of matrices $A$ so that $H^2$ is small. Then we claim that 
\[
\mathrm{TV}(\mathcal M, r_A) \leq H.
\]
This follows because $\mathrm{TV}(p, q) = \frac{1}{2}\int |\sqrt{p} - \sqrt{q}| (\sqrt{p} + \sqrt{q}) \leq \frac{1}{2} H(p,q)\sqrt{4 - H^2(p,q)} \leq H(p,q)$. This shows that polynomial approximation guarantees the existence of a good solution in TV. However, we also have to find this density from samples. This is why to introduce the two other densities in the mixture. In particular, while Hellinger controls TV, it is only upper bounded by KL and so it is not immediate how to optimize log-likelihood. 

The first intuition is that adding the component $h_A$ allows us to transfer the bound from Hellinger to KL. Let us consider $\mathrm{KL}(\mathcal M \parallel r_A) = \int \mathcal M(x) \log(\mathcal M(x)/r_A(x))$. KL can penalize the regions where the ratio $\log(\mathcal M/r_A)$ becomes large. 

We therefore consider the set of points where $r_A$ is indeed a good approximation. Let us set $u(x) = \sqrt{r_A(x)/\mathcal M(x)}$ and consider the set of good points where $r_A$ does not underestimate the true mixture: 
\[
G = \{x : u(x) \geq 1/2\}.
\]
Note that for $x \in G^c,$ $\sqrt{r_A(x)} \leq \sqrt{\mathcal M(x)}/2$ and so $(\sqrt{\mathcal M(x)} - \sqrt{r_A(x)})^2 \geq \mathcal M(x)/4$. Hence, this gives that
$\mathcal M(G^c) \leq 4 H^2$; so the bad set of points has small mass. We now have to control the incurred loss there in the KL. 

Consider the density $\tilde q = (1-\gamma) r_A + \gamma h_A$. It satisfies some key properties:
$\tilde q \geq (1-\gamma) r_A$ and $\tilde q \geq \gamma h_A$. We use these lower bounds as follows:
\[
\mathrm{KL}(\mathcal M \parallel \tilde q) = \int_G \mathcal M \log(\mathcal M/\tilde q) + \int_{G^c} \mathcal M \log(\mathcal M/\tilde q).
\]
For the first term, we use the good set and the fact that $u(x) \geq 1/2$ in $G$ to get pointwise:
\[
-2 \log(u) \leq 2(1-u) + 4(1-u)^2
\]
Applying this we get 
$\int_G \mathcal M \log(\mathcal M/r_A) \leq 5H^2$.
Then the first integral becomes $\int_G \mathcal M \log(\mathcal M/\tilde q) \leq 5H^2 -\log(1-\gamma)$. 

On the bad set, we can directly write
\[
\int_{G^c} \mathcal M \log(\mathcal M/\tilde q) \leq 
\int_{G^c} \mathcal M \log(1/\gamma)
+ \int_{G^c} \mathcal M \log(\mathcal M/h_A)
\]
Here is where the assumption about $h_A$ comes in. Assume that $(\log \mathcal M/h_A)_+ \leq L$. Then the KL on the bad set is controlled by
\[
4H^2 \log(1/\gamma)  + 2HL.
\]
So adding the component $h_A$ gives the desired KL approximation guarantee of \Cref{claim:KL}.

Finally, the component $b$ makes the negative log-likelihood uniformly bounded in order for us to apply uniform convergence bounds. 

\begin{remark}
[Model of Computation]\label{remark:ram}
We use an extended real-RAM computational model with unit-cost scalar
arithmetic, comparisons, square roots, exponentials, and logarithms.
We will now discuss the arithmetic operations of our learning algorithm after the crude estimation stage is implemented. The algorithm then runs projected gradient descent on a log-likelihood objective. Hence, we have to measure the cost of each gradient computation and the projection. 
Finally, 
the learner outputs
the Gaussian crude reference parameters and the
entries of the fitted PSD matrices, which specify a density
evaluator.

Let us fix the $J$ Gaussian crude estimates, the $n$ fresh fitting samples from the target mixture $\mathcal M$, and let
$m=\binom{d+D}{D}$ for the number of Hermite terms. By the structure of the density $q_A$, we have to evaluate $nJ$ the
Gaussian density values as well as all the Hermite features.
These can be done with
$O(Jd^3+nJd^2 + n Jdm))$ arithmetic operations (we perform a Cholesky decomposition $S = L L^\top$ on each one of the $J$ covariances, then we compute the normalized value $y = L^{-1}(x - \nu)$ for each sample and each component, and finally we compute each Hermite term) 
 and $O(nJ)$
exponential evaluations (for the densities $h_{j}$ in.$j \in J)$. Each full likelihood gradient costs
$O(nJm^2)$ arithmetic operations (we can compute the gradient explicitly and observe that each one of the $nJ$ terms requires computing quadratic forms of the form $v_{ij}^\top A_{j} v_{ij}$ which needs $O(m^2)$ operations). Each feasible approximate
projection onto the feasible set costs
$\widetilde O(Jm^3)$ operations.
Thus $T$ projected-gradient iterations have total cost
\[
 O\!\left(Jd^3+nJ(d^2+dm)\right)
 +\widetilde O\!\left(T(nJm^2+Jm^3)\right).
\]
We remark that hence our runtime are on the RAM model and not bit complexity guarantees. We leave a more detailed bit complexity analysis for future work and refer to \cite{bhattacharyya2025approximating} for a potential approach to formalize the transition. As a first step, we note that we can work with the standard real-RAM model by giving a routine to compute exponentials in this model (we only need these for the $n J$ Gaussian density evaluations): to do this we can perform Taylor expansion on the exponential and prove that for any $t \geq 0$ and error $\tau \in (0,1)$, there is an algorithm that computes $E(t,\tau)$ with $e^{-t} \leq E(t,\tau) \leq (1+\tau) e^{-t}$ using $O(\log(2+t) + \log(1/\tau))$ arithmetic operations (see e.g., \cite{brent2010unrestricted}). Moreover, we can apply Gaussian concentration on the drawn points in order to control the inputs $t$ to the above algorithm. 
\end{remark}

A pseudo-code of our algorithm appears in \Cref{alg:psd-gmm}. As a final comment, we explain shortly why our constructed density is efficiently samplable. Let $q_A(x) = (1-2\gamma) r_A(x) + \gamma h_A(x) + \gamma b(x)$. Note that $h_A$ is a GMM so it is efficiently samplable. Assume that there is an efficient sampler for $b$. Then we can sample from $r_A$ using rejection sampling: draw $j$ with probability $w_j = \tr(A_j)$, propose from $b_j(x) = \frac{h_j(x) \|v_j(x)\|^2}{m}$, and accept with probability $r_j(X)/(m b_j(X)) = \frac{v_j(X)^\top A_j v_j(X)}{w_j \|v_j(X)\|^2}$; repeat until acceptance. Finally, it remains to argue about sampling from $b$, which corresponds to sampling from densities of the form Gaussian times Hermite polynomial squared (see \Cref{claim:sampler-base} for details).

\begin{algorithm}[!ht]
\caption{Learning a Gaussian mixture via PSD density fitting}
\label{alg:psd-gmm}
\begin{algorithmic}[1]

\Statex \textbf{Input:}
Sample access to GMM $\mathcal M$;
accuracy $\varepsilon$, failure $\delta$,
and the mixture parameter bounds.

\Statex \textbf{Output:}
PSD matrices $\widehat A=(\widehat A_1,\ldots,\widehat A_J)$
and the learned density $\widehat q=q_{\widehat A}$.

\State Draw $N_1$ independent samples
$S_1\sim\mathcal M^{\otimes N_1}$. 

\State $(h_1,\ldots,h_J)
\gets \textsc{CrudeEstimation}(S_1;\delta/2)$.

\State Clip every reference covariance to have eigenvalues
in $[\alpha,\beta]$.

\State Set $m=\binom{d+D}{D}$, where $D$ is the polynomial approximation degree.
For each reference $h_j$, construct its vector
$v_j(y_j(x))\in\mathbb R^m$ with $y_j(x) = S_j^{-1/2}(x - \nu_j)$ of normalized Hermite polynomials
of degree $\leq D$.

\State Define the feasible parameter set
\[
 \mathcal A=
 \left\{(A_1,\ldots,A_J):
 A_j\succeq0,\quad \sum_{j=1}^J\tr(A_j)=1, A_j \in \R^{m \times m} \right\}.
\]

\State Construct the densities
\[
 \begin{aligned}
 r_A(x)&=\sum_{j=1}^J h_j(x)v_j(x)^\top A_jv_j(x),\\
 h_A(x)&=\sum_{j=1}^J\tr(A_j)h_j(x),\\
 b(x)&=\frac1{Jm}\sum_{j=1}^J h_j(x)\|v_j(x)\|^2.
 \end{aligned}
\]

\State Set
$
 q_A=(1-2\gamma)r_A+\gamma h_A+\gamma b ~\in~
 \mathcal F=\{q_A:A\in\mathcal A\}.
$

\State Draw a fresh batch
$S_2=(X_1,\ldots,X_{N_2})\sim\mathcal M^{\otimes N_2}$,
independently of $S_1$ and the reference construction.

\State Form the empirical negative relative log-likelihood
\[
 \widehat{\mathcal L}(A)
 =
 -\frac1{N_2}\sum_{i=1}^{N_2}
 \log\frac{q_A(X_i)}{b(X_i)}.
\]

\State Initialize $A_j^{(0)}=I_m/(Jm)$ for every $j$.

\For{$t=0,\ldots,T-1$}
 \State Perform a projected gradient step:
 $
 A^{(t+1)}
 =
 \Pi_{\mathcal A}\!\left(
 A^{(t)}-\eta\nabla\widehat{\mathcal L}(A^{(t)})
 \right).
 $
\EndFor

\State Set
$\displaystyle
\widehat A=\frac1T\sum_{t=0}^{T-1}A^{(t)}$.

\State \Return $\widehat A$ and the density evaluator
$\widehat q(x)=q_{\widehat A}(x)$.

\end{algorithmic}
\end{algorithm}

\subsection{A Broader View of Our Results}
A different way to consider our algorithmic approach is via an efficient reduction that
reduces density evaluation and learning to sample to an oracle for crude list-decodable learning and the existence of low-degree polynomial approximation of square-roots of density ratios.
\begin{figure}[!ht]
    \centering
    \includegraphics[width=0.8\linewidth]{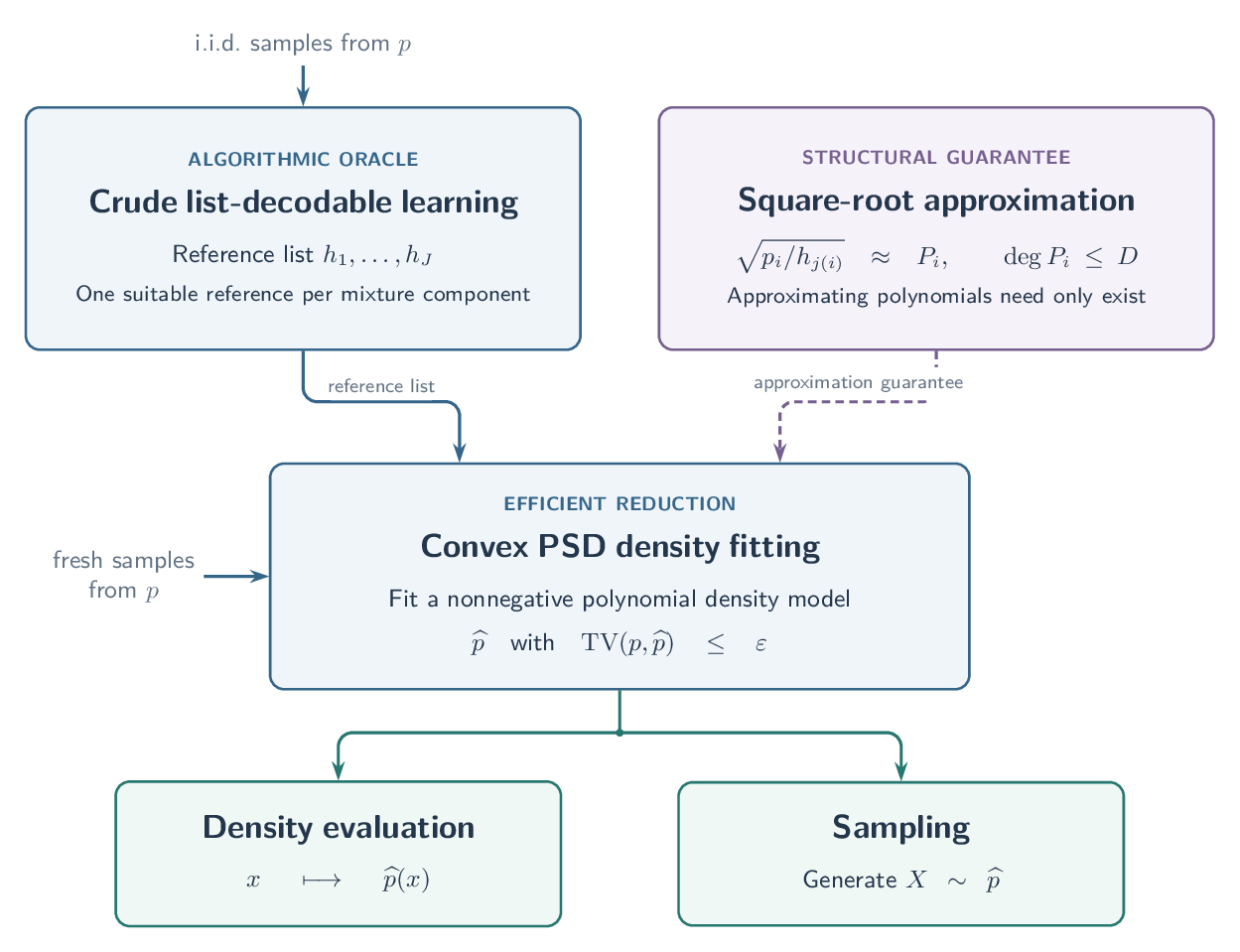}
    \caption{Sketch of our reduction.}
    \label{fig:placeholder}
\end{figure}

As a result of the above scheme, different crude list-decodable learning algorithms induce different runtime for GMM density evaluation and sampling. These different results can be summarized in \Cref{tab:gmm-runtime}.
\begin{table}[!ht]
\centering
\small
\renewcommand{\arraystretch}{1.4}
\begin{tabular}{@{}p{0.55\linewidth}cc@{}}
\toprule
Model
& Runtime
& Runtime for $\lambda_{\min}=\Theta(1/k)$ \\
\midrule
General GMMs with \cite{ivkov2022list} warm-start (\Cref{sec:condition-number})
& $d^{\mathrm{poly}(1/\lambda_{\min})\log(1/\varepsilon)}$
& $d^{\mathrm{poly}(k)\log(1/\varepsilon)}$ \\

Well-conditioned GMMs with \cite{kothari_better_2017} warm-start (\Cref{sec:improve}) 
& $d^{O(\log^2(\lambda_{\min}^{-1})+\log(1/\varepsilon))}$
& $d^{O(\log^2(k)+\log(1/\varepsilon))}$ \\
\bottomrule
\end{tabular}
\caption{
Runtime guarantees where $d> 1$ and
$\mathrm{polylog}(1/\delta)$ factors are suppressed.
The first row has no dependence on condition numbers.
For the well-conditioned rows, we assume that $\beta/\alpha=O(1)$.
The last column depicts the runtime for balanced mixtures.
}
\label{tab:gmm-runtime}
\end{table}

We use three different list-decodable algorithms that need different conditions and achieve different guarantees as seen in \Cref{tab:gmm-runtime}. \Cref{gmm} corresponds to the first row of the table, while \Cref{thm:gmm} to the third. The second row is not presented as a result since it is slower in terms of runtime but was the starting point of our work, so we decided to include it for comparison. Let us discuss the three warm-starts. Recall that 
we seek a list $\mathcal W=\{(\nu_j,S_j)\}_{j=1}^J$
containing a suitable reference for every true component.

\paragraph{(i) Ivkov--Kothari: relative references for general GMMs.} Another way to get a crude list is to apply the algorithm for \cite{ivkov2022list} for each component treating the other components of the mixture as outliers. For this, 
no spectral bounds or radius assumption are required, as in the previous spectral approach. In this case, \Cref{lem:crude-list2} returns a list of size $2^{\poly(1/\lambda_{\min}})$ and the runtime is $\poly(d)^{\poly(1/\lambda_{\min})}$.

For some $\Delta=\operatorname{poly}(1/\lambda_{\min})$, each component $\mathcal N(\mu_i, Q_i)$
has a matched candidate $\mathcal N(\nu_j, S_j)$ satisfying
\[
\Delta^{-1}Q_i\preceq S_j\preceq\Delta Q_i,
\qquad
\|Q_i^{-1/2}(\mu_i-\nu_j)\|_2\le\Delta,
\qquad
\|Q_i^{-1/2}S_jQ_i^{-1/2}-I\|_F\le\Delta.
\]
This relative well-conditioned property is sufficient to make the polynomial approximation work.

\paragraph{(ii) Kothari-Steinhardt: list-decodable mean estimation.}
Theorem~5.5 of \cite{kothari_better_2017} is a list-decodable
{mean-estimation} theorem.
Given $N$ points in $\mathbb R^m$ with an inlier fraction $\rho$
whose centered $2h$-th moments have an SoS certificate with
scale $B$, it returns at most $4/\rho$ candidate means,
one with error
\[
O(B\rho^{-1/h}),
\]
in time $(Nm)^{O(h)}$. This can be used to give a list of means where $h \approx \log(1/\lambda_{\min}),$ $\rho = \lambda_{\min}$ and $B$ can be controlled by the covariance upper bound of the well-conditionedness assumption. For the covariance list, we can perform a reduction to mean estimation (see \Cref{sec:improve}). For every component, we can get a pair satisfying
\[
\|\mu_i-\nu_j\|^2=O(\beta h) ,
\qquad
\|Q_i-S_j\|_F=O(\beta h).
\]
The list has size at most $O(1/\lambda_{\min}^4)$ and the runtime of the process is $d^{O(h^2)}$. Moreover, one can ensure that $\alpha I\preceq S_j\preceq\beta I$.
Since $h \approx \log(1/\lambda_{\min})$, in combination with the polynomial approximation result, gives the runtime of the last row of \Cref{tab:gmm-runtime}.

\begin{remark}
[Comparison of list-decodable algorithms]
For the proof of the general GMMs result, we use the procedure of \cite{ivkov2022list}, while for the well-conditioned case we use that of \cite{kothari_better_2017}. We believe it is helpful to explain some intuitive differences in terms of the covariance list. First, the process of \cite{kothari_better_2017} provides an \emph{additive} guarantee in Frobenius norm and needs in the argument the parameter $\beta$ (this additive result is obtained by lifting the observations, which lie in $\R^d$, in the space of symmetric matrices $\R^{d^2}$ and then solving a mean estimation problem in this space). The lower bound $Q_i \succeq \alpha I_d$ is crucial when turning this additive estimate into a useful density reference. In particular, since both $Q,S$ have spectrum in $[\alpha,\beta]$, we can turn the additive guarantee to relative. However, this approach cannot be used for general covariances without such spectral bounds. 
This is where the work of \cite{ivkov2022list} becomes crucial for general GMMs: this result provides a \emph{relative} Frobenius norm estimation for some $\Delta = \poly(1/\lambda_{\min})$. Hence, we can make the polynomial approximation  still go through (with a worse degree) without the need for spectral bounds on the true matrix $Q$.
\end{remark}

\subsection{Further related work}

\paragraph{GMM Density Evaluation and Generation}
We have already discussed general algorithms for GMM density estimation and learning to sample in the introduction. Here, we review some faster algorithms for density evaluation in special cases. In the special case of identity covariance Gaussians, there is a  density estimation algorithm (in the sense of an evaluator) in quasi-polynomial in the number of components $k$: {this algorithm is by} \citet{diakonikolas2020small} {and its} sample and time complexity scale as $\poly(d)\, (\frac{k}{\epsilon})^{\log^2 k}$.
The runtime of this result is an improvement on the work of
\citet{suresh2014near} who gave an algorithm for learning mixtures of spherical Gaussians with $\poly(d,k,\frac{1}{\epsilon})$ samples {and} $\poly(d)\,(\poly(\frac{k}{\epsilon}))^{\poly(k)}$ runtime. Recently, there was also important progress by \citet{diakonikolas2024implicit} that gives $\poly(d,k,1/\epsilon)$ GMM density generator for spherical Gaussians under the condition that the means lie in a ball of radius $O(\sqrt{\log k}).$

We now turn our attention to lower bounds.
For GMM density estimation, there are also multiple computational lower bounds.
\citet{diakonikolas2017statistical} showed that density estimation of Gaussian mixtures incurs a super-polynomial lower bound in the restricted statistical query (SQ) model. In particular, they show that any SQ algorithm giving density estimates requires ${d}^{\Omega(k)}$ queries to an SQ oracle of precision ${d}^{-O(k)}$; this leads to a super-polynomial runtime as long as $k$ is {not a constant}. Note that SQ lower bounds also transfer to learning to sample (see \cite{chewi2025ddpm}).
Also, recent works by  \citet{bruna2021continuous} and \citet{gupte2022continuous} prove cryptographic hardness for GMM density estimation based on lattice problems. Finally, the works of \cite{song2024cryptographic,chewi2025ddpm} prove cryptographic hardness for GMM score estimation. Finally, there are many algorithmic works studying how to go beyond Gaussian mixture models, e.g., \cite{hopkins2018mixture,diakonikolas2024sos,kothari_outlier-robust_2017,diakonikolas2025clustering,dasgupta2005learning,kalavasis2026learning,gatmiry2024learning}; understanding the generality of our approach is an interesting direction.

\paragraph{Polynomial Approximation}
Our use of polynomial approximation of square-root density ratios
is related to classical semi-non-parametric density estimation.
In a seminal work, \citet{gallant1987semi} (and follow-up by \citet{fenton1996convergence}), inspired by the work of \cite{phillips1983era}, consider densities of the form
$h P^2/\int  hP^2$, where $h$ is a reference density and $P$ is a
polynomial. For Gaussian references, this construction corresponds
to approximating square-root densities by Hermite-function
expansions, or equivalently approximating $\sqrt{q/h}$ in $L^2(h)$.
Also, the approximation of square-roots of densities appears in the sampling literature and transport-based density estimation methods \cite{cui2023self,westermann2023measure}.
However, we explore algorithmic implications of this phenomenon and use the crude estimates to show the existence of low-degree polynomials. 
More recently, the work of \citet{diakonikolas2024implicit} used Hermite expansions of density ratios as a tool to learn spherical Gaussian mixtures with bounded means (among other results) in polynomial time. Similar 
density ratio approximations appear in the work of \citet*{chandrasekaran2024smoothed} on smoothed PAC learning.
Finally, at a technical level, the manipulation of the truncated Hermite expansion for the polynomial approximation was also recently studied in mathematical physics \cite{shim2026parameter}.

\paragraph{PSD density models and sampling}
Positive-semidefinite (PSD) models parameterize nonnegative
functions as $f_A(x)=\phi(x)^\top A\phi(x)$, where $A\succeq0$.
\citet{marteau2020non}
developed this framework for nonnegative function estimation,
establishing representer theorems and preserving convexity
in the PSD coefficients. They also fit the densities using convex negative log-likelihood, in a similar way as we do. \citet{rudi2021psd} studied Gaussian-kernel PSD models
for probability densities, proving approximation and statistical
learning guarantees and showing that integration, marginalization,
and multiplication admit tractable matrix formulations.
\citet{marteau2022sampling}
subsequently developed algorithms for generating independent
approximate samples from these models through recursive
partitioning and integration. Similar ideas about density estimation and semi-definite programming appear in the optimization literature as well \cite{fushiki2006maximum}. Recently, the PSD fitting toolbox was also employed for missing data imputation \cite{basteri2026distributionally}.

\subsection{AI Methodology}
This project started with the goal of understanding the implications of the crude estimation routine of \cite{chen2024learning} to learning to sample and density estimation for GMMs and whether the tools of \cite{chewi2025ddpm} could be applied for general GMMs.
With the assistance of AI models (ChatGPT), we understood that there are multiple obstacles in the design of a score-based procedure for density estimation of general GMMs and hence we investigated whether this crude estimation procedure could be useful in different ways. 

We then had various rounds of interaction with the AI models, guiding the model to start with the crude estimation routine and then develop polynomial approximation results that would aim for the density of the components instead of the score functions (using the crude list of density estimates). The models proposed the approximation of the square-root of density ratios between the true component and the crude estimate (which we traced back to works in statistics \cite{gallant1987semi}) as well as the connection with the works of \citet{rudi2021psd,marteau2022sampling} for sampling from PSD representations. The second connection ultimately led to the likelihood-based approach that we are using, which can prove a weaker variant (slower runtime) of \Cref{thm:gmm} (for well-conditioned GMMs with additional assumptions).

Later, we understood that we can replace the crude estimation step of \cite{chen2024learning} with list-decoding algorithms and that the above ideas could be packed in a reduction from density estimation and learning to sample to list-decodable learning. We then guided the AI models to use such tools (e.g., \cite{kothari_better_2017}) in order to remove the dependence on the condition numbers; this led us to the work of \citet{ivkov2022list} on list-decodable covariance estimation that can be used as a different warm-start for our reduction, as we discuss in \Cref{sec:condition-number}, that gives \Cref{gmm}. Similarly, we used the procedure of \citet{kothari_better_2017} to get \Cref{thm:gmm} in \Cref{sec:improve}.  
During these interactions, we simplified parts of the analysis and prepared the manuscript. AI models generated the figures of the manuscript and assisted with the numerical simulations of \Cref{experiment}. 

\paragraph{Subsequent advances.} In the final stages of preparing this manuscript, after interacting with ChatGPT Astra 6.3 and using the present manuscript as input, we obtained an algorithm for GMM density estimation that runs in time $(dk)^{O(k)}/\epsilon^2$ and which we will present in a companion paper (the algorithm uses the same reduction as this paper but with a different crude estimation reference list algorithm). We provide a first exposition of this algorithm in a \href{https://github.com/AlkisK/optimal_density_estimation_GMMs}{Github repository} and a Lean certificate of the current paper in \href{https://github.com/AlkisK/Learning_GMMs_using_PSD_Density_Fitting/blob/main/README.md}{Lean}. 

\section{Preliminaries}
\label{sec:prelim}
For densities $p,q$, write
\[
 H^2(p,q) = \int_{\R^d}(\sqrt p-\sqrt q)^2,
 \qquad \mathrm{TV}(p,q)=\frac12\int_{\R^d}|p-q|,
 \qquad \mathrm{KL}(p\parallel q)=\int_{\R^d}p\log\frac pq.
\]
The Euclidean norm, Frobenius norm, and operator norm are denoted by $\left\|\cdot\right\|$, $\left\|\cdot\right\|_F$, $\left\|\cdot\right\|_{\mathrm{op}}$ respectively. For a scalar $u>0$, let $\log_+u=\max(0,\log u)$. Let $\varphi_d$ be the standard Gaussian density on $\R^d$. The normalized probabilists' Hermite polynomials are
\[
 H_\xi(y)=\prod_{r=1}^d\frac{\mathrm{He}_{\xi_r}(y_r)}{\sqrt{\xi_r!}},
 \qquad \xi\in\mathbb Z_{\geq0}^d,
\]
where $\exp(ty-t^2/2)=\sum_{n\geq0}\mathrm{He}_n(y)t^n/n!$.
They form an orthonormal basis of $L^2(\varphi_d)$. Their total degree is $|\xi|=\sum_r\xi_r$, and we write $\xi!=\prod_r\xi_r!$. For $h_j=\N(\nu_j,S_j)$, the functions $H_\xi(S_j^{-1/2}(x-\nu_j))$ are orthonormal in $L^2(h_j)$. We write $v_j(x)\in\R^N$ for their vector over all $|\xi|\leq D$, including the constant polynomial. For a real-valued function $f$, we also write $\|f\|_{L^2(h)}^2 = \int h f^2$.

\section{Existence of polynomial approximation for density ratios}
\label{sec:hermite}
In this section, we prove that given two Gaussian distributions $q, h$ whose parameters are relatively close, the density ratio $\sqrt{q/h}$ can be well-approximated in terms of $L^2(h)$ by a low-degree polynomial. In what follows, the reader should think of $v_\mu, v_Q$ as the approximations given by the crude estimation procedure to the true 
component, i.e., we think of $q$ as the true component and $h$ as its crude estimation.

\begin{lemma}[Polynomial approximation of a square-root Gaussian ratio]
\label{lem:gaussian-root-polynomial}
Let $q=\N(\mu,Q)$ and $h=\N(\nu,S)$, where
$0<\alpha\leq\beta$ and
\[
 \alpha I_d\preceq Q,S\preceq\beta I_d,
 \qquad
 \|\mu-\nu\|\leq v_\mu,
 \qquad
 \|Q-S\|_F\leq v_Q.
\]
For every integer $D\geq0$, there exists a polynomial $P_D$
of total degree at most $D$ such that
\[
 \E_h\left(P_D-\sqrt{q/h}\right)^2
 \leq
 \exp\left(
 \frac5{16}\left(\frac{v_Q}{\alpha}\right)^2
 +\frac{v_\mu^2}{6\beta}
 -\frac{\alpha(D+1)}{3\beta}
 \right).
\]
\end{lemma}

\begin{proof}
We will first normalize the reference Gaussian $h$ and expand the
square-root likelihood ratio in the Hermite basis. Our goal is to
control an (exponentially weighted) tail sum of the Hermite
coefficients, showing that the truncated at degree $D$ Hermite polynomial gives a good approximation in $L^2(h)$.

Let us set the condition number as $\kappa=\beta/\alpha$ and introduce the coordinates
\[
 y=S^{-1/2}(x-\nu),
 \qquad
 \mu'=S^{-1/2}(\mu-\nu),
 \qquad
 Q'=S^{-1/2}QS^{-1/2}.
\]
In these coordinates, $h$ becomes the standard Gaussian density
$\varphi_d$ and $q$ becomes $\N(\mu',Q')$. Their square-root
likelihood ratio is
\[
 f(y)
 = \sqrt{q(y)/\phi_d(y)} = 
 \det(Q')^{-1/4}
 \exp\left(
 -\frac14(y-\mu')^\top(Q')^{-1}(y-\mu')
 +\frac14\|y\|^2
 \right).
\]

\begin{claim}
\label{claim:root-whitening}
The transformed parameters satisfy
\[ \kappa^{-1}I_d\preceq Q'\preceq\kappa I_d,
 \qquad
 \|Q'-I_d\|_F\leq\frac{v_Q}{\alpha},
 \qquad
 \|\mu'\|^2\leq\frac{v_\mu^2}{\alpha}.
\]Moreover, it holds that  $\|f\|_{L^2(\varphi_d)}^2=1$.
\end{claim}

\begin{proof}[Proof of \Cref{claim:root-whitening}]
The covariance bounds give
$
 Q'\succeq\alpha S^{-1}\succeq\frac{\alpha}{\beta}I_d,
 Q'\preceq\beta S^{-1}\preceq\frac{\beta}{\alpha}I_d.
$
Also, we have that
$
 Q'-I_d=S^{-1/2}(Q-S)S^{-1/2}
$
and so we can write
\[
 \|Q'-I_d\|_F
 \leq
 \|S^{-1/2}\|_{\mathrm{op}}^2\|Q-S\|_F
 \leq\frac{v_Q}{\alpha}.
\]
Similarly, we can write
$
 \|\mu'\|^2
 \leq
 \|S^{-1/2}\|_{\mathrm{op}}^2\|\mu-\nu\|^2
 \leq\frac{v_\mu^2}{\alpha}.
$
Finally, $f^2\varphi_d$ is the density of $\N(\mu',Q')$,
and hence $\|f\|^2_{L^2(\phi_d)} = \int f^2\varphi_d=1$.
\end{proof}

Let $\{H_\xi\}_{\xi\in\mathbb N_0^d}$ be the orthonormal Hermite
basis of $L^2(\varphi_d)$, and write the expansion of $f$ as
\[
 f=\sum_{\xi \in \mathbb N_0^d} c_\xi H_\xi,
 \qquad
 c_\xi=\E_{\varphi_d}[fH_\xi].
\]
By \Cref{claim:root-whitening} and Parseval's identity,
$\sum_\xi c_\xi^2=1$. Thus the squared coefficients describe
how the mass of $f$ is distributed across Hermite degrees.
The next claim bounds the mass above degree $D$ using an
exponential moment (we think of $(c_\xi^2)$ as a probability distribution on $\xi$).

\begin{claim}
\label{claim:root-hermite-tail}
Let
$
 \widetilde P_D=\sum_{|\xi|\leq D}c_\xi H_\xi.
$
For every $\rho>1$ with
$S_\rho = \sum_\xi\rho^{|\xi|}c_\xi^2<\infty$, we have that
\begin{equation}
 \|f-\widetilde P_D\|_{L^2(\varphi_d)}^2
 \leq
 \rho^{-(D+1)}S_\rho.
 \label{eq:hermite-tail}
\end{equation}
\end{claim}

\begin{proof}[Proof of \Cref{claim:root-hermite-tail}]
By orthonormality, it holds that
$
 \|f-\widetilde P_D\|_{L^2(\varphi_d)}^2
 =
 \sum_{|\xi|>D}c_\xi^2.
$
Every index in this sum satisfies $|\xi|\geq D+1$, so
\[
 \sum_{|\xi|>D}c_\xi^2
 \leq
 \rho^{-(D+1)}
 \sum_{|\xi|>D}\rho^{|\xi|}c_\xi^2
 \leq
 \rho^{-(D+1)}S_\rho.
\]
\end{proof}
Another way to see the above claim is as applying Markov's inequality on the random variable with distribution $(c_{\xi}^2)$. 
Note that in the above claim, increasing $\rho$ makes the decay $\rho^{-D-1}$ better but also makes $S_\rho$ larger. Hence, we need to find the $\rho$ that balances the two terms.
So, it remains to find a value of $\rho>1$ for which $S_\rho$ is
controlled. Recall that $\kappa = \beta/\alpha$ is the condition number.
\begin{claim}
[Implied by page 3 of \cite{shim2026parameter}]
\label{claim:root-weighted-identity}
Set $\rho = 1+ \frac{1}{2 \kappa}$.
Then, the sum $S_\rho$ is finite and
\begin{equation}
 S_\rho
 =
 \det(I_d-\eta W)^{-1/2}
 \exp\left(
 \frac {1}{4\kappa}\,(\mu')^\top
 \bigl(2I_d- \frac{1}{2\kappa}(Q'-I_d)\bigr)^{-1}\mu'
 \right).
 \label{eq:weighted-root-identity}
\end{equation}
where $W=(Q'-I_d)(Q')^{-1}(Q'-I_d)$ and $\eta = (\rho^2-1)/4$.
\end{claim}

\begin{proof}[Proof of \Cref{claim:root-weighted-identity}]
We apply the Gaussian Hermite identity from
\Cref{sec:weighted-identity}. To check that $S_\rho$ is finite for this value of $\rho$, 
we have to show that $\rho$ times the operator norm of the  matrix $B$, defined as $B=(Q'-I_d)(Q'+I_d)^{-1}$, is at most 1. This condition follows by the proof of \Cref{sec:weighted-identity}.
We note that every eigenvalue $\theta$ of $Q'$ (which belongs
to $[\kappa^{-1},\kappa]$ by assumption) corresponds to an eigenvalue $(\theta-1)/(\theta+1)$ of $B$. This means that 
\[
\|B\|_{\mathrm{op}} \leq \frac{\kappa - 1}{\kappa + 1}
\]
Therefore, we have 
\[
 \rho \|B\|_{\mathrm{op}}
 \leq
 \left(1+\frac1{2\kappa}\right)
 \frac{\kappa-1}{\kappa+1}
 <1.
\]
The identity consequently applies and gives
\eqref{eq:weighted-root-identity}.
\end{proof}

Taking logarithms in~\eqref{eq:weighted-root-identity}, we can express
 $\log S_\rho$ into a covariance term and a mean term:
\[
 \log S_\rho
 =
 -\frac12\log\det(I_d-\eta W)
 +
 \frac 1{4\kappa}\,(\mu')^\top
 \bigl(2I_d-\frac{1}{2\kappa}(Q'-I_d)\bigr)^{-1}\mu'.
\]
We bound these two terms separately.

\begin{claim}
\label{claim:root-covariance}
It holds that
\[
 -\frac12\log\det(I_d-\eta W)
 \leq
 \frac5{16}\|Q'-I_d\|_F^2.
\]
\end{claim}

\begin{proof}[Proof of \Cref{claim:root-covariance}]
Let $\theta_1,\ldots,\theta_d$ be the eigenvalues of $Q'$.
The corresponding eigenvalues of $W$ are
\[
 r_\ell=\frac{(\theta_\ell-1)^2}{\theta_\ell}.
\]
Since $\theta_\ell\in[\kappa^{-1},\kappa]$,
\[
 0\leq r_\ell
 =\theta_\ell+\theta_\ell^{-1}-2
 \leq\kappa+\kappa^{-1}-2
 \leq\kappa.
\]
Also,
\[
 \eta
 =
 \frac1{4\kappa}+\frac1{16\kappa^2}
 \leq\frac5{16\kappa}.
\]
Thus $0\leq\eta r_\ell\leq5/16$ for every $\ell$.
Using $-\frac12\log(1-u)\leq u$ on the interval $u \in [0,1/2]$ and since the determinant of the matrix is the product of its eigenvalues:
\[
 -\frac12\log\det(I_d-\eta W)
 =
 -\frac12\sum_{\ell=1}^d\log(1-\eta r_\ell)
 \leq
 \eta\sum_{\ell=1}^d r_\ell.
\]
Finally, $\theta_\ell^{-1}\leq\kappa$ gives
\[
 \sum_{\ell=1}^d r_\ell
 =
 \sum_{\ell=1}^d
 \frac{(\theta_\ell-1)^2}{\theta_\ell}
 \leq
 \kappa\sum_{\ell=1}^d(\theta_\ell-1)^2
 =
 \kappa\|Q'-I_d\|_F^2.
\]
Combining the last two bounds proves the claim.
\end{proof}

\begin{claim}
\label{claim:root-mean}
It holds that
\[
 \frac{1}{4\kappa}\,(\mu')^\top
 \bigl(2I_d-\frac{1}{2\kappa}(Q'-I_d)\bigr)^{-1}\mu'
 \leq
 \frac{\|\mu'\|^2}{6\kappa}.
\]
\end{claim}

\begin{proof}[Proof of \Cref{claim:root-mean}]
Set $t = 1/(2\kappa)$.
Since $Q'\preceq\kappa I_d$,
\[
 2I_d-t(Q'-I_d)
 \succeq
 \bigl(2-t(\kappa-1)\bigr)I_d
 \succeq
 \frac32 I_d.
\]
Taking inverses gives
\[
 \bigl(2I_d-t(Q'-I_d)\bigr)^{-1}
 \preceq\frac23 I_d.
\]
Consequently,
\[
 \frac t2\,(\mu')^\top
 \bigl(2I_d-t(Q'-I_d)\bigr)^{-1}\mu'
 \leq
 \frac t3\|\mu'\|^2
 =
 \frac{\|\mu'\|^2}{6\kappa}.
\]
\end{proof}
Combining
Claims~\ref{claim:root-weighted-identity}--\ref{claim:root-mean} yields
$
 \log S_\rho
 \leq
 \frac5{16}\|Q'-I_d\|_F^2
 +\frac{\|\mu'\|^2}{6\kappa}
 \leq
 \frac5{16}\left(\frac{v_Q}{\alpha}\right)^2
 +\frac{v_\mu^2}{6\beta}.
$
Moreover, we have that
$
 \log\rho
 =
 \log\left(1+\frac1{2\kappa}\right)
 \geq
 \frac{1}{2\kappa+1}
 \geq
 \frac1{3\kappa}.
$
Applying \Cref{claim:root-hermite-tail}, we obtain
\[
 \|f-\widetilde P_D\|_{L^2(\varphi_d)}^2
 \leq
 \exp\left(
 \frac5{16}\left(\frac{v_Q}{\alpha}\right)^2
 +\frac{v_\mu^2}{6\beta}
 -\frac{D+1}{3\kappa}
 \right).
\]
Finally, let us set
$
 P_D(x)=\widetilde P_D\bigl(S^{-1/2}(x-\nu)\bigr).
$
and note that
$
 \E_h\left(P_D-\sqrt{q/h}\right)^2
 =
 \|f-\widetilde P_D\|_{L^2(\varphi_d)}^2.
$ This completes the proof.
\end{proof}

\subsection{Turning a polynomial into a density}
Given the polynomial of the previous section, we can turn the polynomial approximation into a
normalized density.
\begin{lemma}
\label{lem:rootdensity}
Suppose that $\E_{h}(P-\sqrt{q/h})^2 \leq a^2$ with $0 < a < 1$ for some densities $q,h$ with $q \ll h$. Then it holds that:
\begin{enumerate}
    \item $\left\|P\right\|_{L^2(h)}>0$ and 
    \item the function
$
f = h P^2/\left\|P\right\|_{L^2(h)}^2
$
is a probability density with 
 $H^2(q,f) \leq 2a^2$.
\end{enumerate}
\end{lemma}
\begin{proof}
Strict positivity follows by the fact that $a$ is strictly less than 1. Set $s=\sqrt{q/h}$.
Since $\|s\|_{L^2(h)}=1$ and by writing $s = P + (s-P)$, we have
\[
 1 = \|s \|_{L^2(h)} 
 \leq \|P\|_{L^2(h)} + \|s-P\|_{L^2(h)} \leq \|P\|_{L^2(h)} + a\,.
\]
Thus $f$ is well-defined, nonnegative, and integrates to one. Finally, we have that
\[
H^2(q,f) = \int (\sqrt{q} - \sqrt{h} |P|/\|P\|_{L^2(h)})^2 = \int q ~+~ \frac{1}{\|P\|_{L^2(h)}^2} \int h P^2 - \frac{2}{\|P\|_{L^2(h)}} \int \sqrt{qh} |P|\,.
\]
Hence, 
\[
H^2(q,f) = 2 - \frac{2}{\|P\|_{L^2(h)}} \int |P| \sqrt{qh} 
\]
Our assumption gives 
\[
a^2 \geq \int h (P - \sqrt{q/h})^2 = \int h (P^2 + q/h - 2 P \sqrt{q/h}) = \|P\|_{L^2(h)}^2 + 1 - 2\int P \sqrt{qh}\,.
\]
Since $|P| \geq P$,
this means that
\[
H^2(q,f) \leq 2 - \frac{ \|P\|_{L^2(h)}^2 + 1 - a^2}{\|P\|_{L^2(h)}} = 2 - (\|P\|_{L^2(h)} + \frac{1-a^2}{\|P\|_{L^2(h)}}) \leq 2(1- \sqrt{1-a^2}) \leq 2 a^2\,,
\]
where we used the AM-GM inequality and the fact that $0 \leq a < 1$.
\end{proof}

\section{Convex density fitting}
\label{sec:learning}

\subsection{Constructing the Family of Densities}

Let us start with a single reference density $h_j=\N(\nu_j,S_j)$,
$j\in[J]$. Recall that this density is known and was obtained in the
first stage of crude estimation. Suppose that a polynomial $P$
approximates the square-root likelihood ratio
$\sqrt{q_i/h_j}$, where $q_i$ is one of the target components.
Informally, the idea is that
\[
 P(x)\approx\sqrt{\frac{q_i(x)}{h_j(x)}}
 \quad\Longrightarrow\quad
 h_j(x)P(x)^2\approx q_i(x).
\]
This suggests approximating each target component by a reference
Gaussian multiplied by a squared polynomial. We will use a matrix
representation of these polynomials to obtain a convex family.

Fix an integer $D > 0$. For each $j$, let $v_j(x)$ be the
column vector of all normalized Hermite polynomials of total degree
at most $D$, evaluated at $S_j^{-1/2}(x-\nu_j)$. Write
\[
 m=\binom{d+D}{D}.
\]
The coordinates of $v_j$ are orthonormal under $h_j$, and hence
\[
 \E_{h_j}[v_jv_j^\top]=I_m.
\]
The vector also includes the constant polynomial, so
$\|v_j(x)\|^2\geq1$ for every $x$. Let us write a polynomial of degree at most $D$ in this basis as
$P(x)=c^\top v_j(x)$. Then
\[
 P(x)^2=v_j(x)^\top cc^\top v_j(x).
\]
Thus a squared polynomial corresponds to a rank-one
positive-semidefinite (PSD) matrix $cc^\top$. More generally, every
PSD matrix $A_j$ is a sum of matrices of the form $cc^\top$, so
$v_j^\top A_jv_j$ represents a sum of squared polynomials.
Allowing such matrices lets us combine several polynomial
approximations associated with the same reference density.
This is useful because several target components may be matched to
the same reference. It remains to ensure that the resulting function integrates to one.
By Hermite orthonormality,
\[
 \int_{\R^d}h_j(x)v_j(x)^\top A_jv_j(x)\,dx
 =
 \tr\!\left(A_j\E_{h_j}[v_jv_j^\top]\right)
 =
 \tr(A_j).
\]
Hence $\tr(A_j)$ is exactly the total mass contributed by the
$j$-th reference and the first equality comes from the identity $\tr(A \cdot vv^\top) = v^\top A v$. We therefore optimize over full PSD matrices
belonging to the convex set
\[
 \mathcal A=
 \left\{(A_1,\ldots,A_J):
 A_j\succeq0,\quad
 \sum_{j=1}^J\tr(A_j)=1\right\},
\]
and, for $A\in\mathcal A$, define
\begin{equation}
 r_A(x)=\sum_{j=1}^J h_j(x)v_j(x)^\top A_jv_j(x).
 \label{eq:paper-r}
\end{equation}
The PSD constraints ensure that $r_A$ is nonnegative, while the
trace constraint ensures that it integrates to one. The rank-one
matrices above will be used to construct an accurate member of this
family, while our optimization ranges over all of $\mathcal A$.

To control both the approximation error in KL divergence
and the loss used for fitting, we introduce two additional densities:
\begin{align}
 h_A(x)
 &=\sum_{j=1}^J\tr(A_j)h_j(x),
 \label{eq:paper-h}\\
 b(x)
 &=\frac{1}{Jm}\sum_{j=1}^J h_j(x)\|v_j(x)\|^2.
 \label{eq:paper-b}
\end{align}
Let us explain their roles.

\paragraph{Challenge I} Using the polynomial approximation, we can get closeness in Hellinger distance. However, this does not imply good KL divergence. To fix this issue, we need the density $h_A$.
The density $h_A$ assigns to each
reference $h_j$ the same total mass that this reference contributes
to $r_A$. For the approximation constructed below, these weights
will recover the mixture of references matched to the target
components. Adding a small amount of $h_A$ will then allow us to
convert the polynomial approximation into a KL guarantee. Note that $\int h_A=\sum_j\tr(A_j)=1$.

\paragraph{Challenge II} A natural objective to optimize in order to find $A$ is to minimize 
\[
-\log r_A(x)
\]
over $A \in \mathcal A$. However, this objective can be unbounded and we may have issues dealing with uniform convergence. 
The density $b$ is fixed and depends only on the known references
and the degree $D$. Its definition ensures that
$h_j(x)\|v_j(x)\|^2\leq (Jm)b(x)$ for every $j$ and $x$.
Together with the PSD and trace constraints, this will give a
common upper bound for all candidates. Adding a small amount of
$b$ also gives a common lower bound, allowing us to work with a
uniformly bounded relative log loss, as we will see below. Note that
$\E_{h_j}\|v_j\|^2=m$, so $\int b=1$.

\paragraph{Family of Densities}
For $0<\gamma\leq1/4$, we now set
\begin{equation}
 q_A=(1-2\gamma)r_A+\gamma h_A+\gamma b.
 \label{eq:paper-model}
\end{equation}
This is a probability density, and our family is
\[
 \mathcal F=\{q_A:A\in\mathcal A\}.
\]
Finally, $q_A(x)\geq\gamma b(x)>0$ for every $x$, and $q_A$ depends
affinely on $A$. Since $\mathcal A$ is convex, the negative
log-likelihood is a convex function of the optimization variables.
These properties will allow us to fit the family from samples
using convex optimization.

\paragraph{Learning Algorithm} Our learning algorithm will compute matrices $\widehat A_1,...,\widehat A_J$ such that $\widehat A_j \succeq 0$ and $\sum_j  \mathrm{tr}(\widehat A_j) = 1$ and
\[
\widehat q(x) = (1-2\gamma) \sum_{j=1}^J h_j(x) v_j(x)^\top \widehat A_j v_j(x)
+ \gamma \sum_{j=1}^J \mathrm{tr}(\widehat A_j) h_j(x) + \gamma b(x)\,.
\]
Note that this density is easy to evaluate. We will also see that it is efficiently samplable. Our algorithm in order to find $\widehat A$ will minimize the following empirical objective given $X_1,...,X_n \sim \mathcal M$:
\[
\min_{A \in \mathcal A} -\frac{1}{n} \sum_{i=1}^n \log(q_A(X_i)/b(X_i))\,.
\]
Note that 
for every $A\in\mathcal A$ and every $x\in\R^d$, it holds that
\begin{equation*}
 \gamma b(x)\leq q_A(x)\leq Jm b(x).
\end{equation*}
Hence, it holds that 
$
 \ell_A(x)=-\log\frac{q_A(x)}{b(x)}
 \in[-\log (Jm),\log(1/\gamma)]
$
is convex in $A \in \mathcal A$. Also, normalizing with $b$ in the objective does not affect the optimization landscape since $b$ does not depend on $A$.

\subsection{Existence of a good solution}
\label{subsec:good-solution}

Let us now show that the family $\mathcal F$ contains a density with
small KL divergence from the target $\mathcal M = \sum_i \lambda_i q_i$. The polynomial approximation
will first give a density that is close to $\mathcal M $ in Hellinger distance.
To obtain a KL guarantee, we will use the additional Gaussian term
$h_A$. Our goal is to show that there is a matrix $A^\star \in \mathcal A$ such that
\[
\mathrm{KL}(\mathcal M  \parallel q_{A^\star}) \leq O(\epsilon^2)\,.
\]
Let us assume that there is
$P_i=c_i^\top v_{j(i)}$ such that
\begin{equation}
 \left\|P_i-\sqrt{q_i/h_{j(i)}}\right\|_{L^2(h_{j(i)})}
 \leq \epsilon_0 <  1.
 \label{eq:paper-root-tolerance}
\end{equation}
Let us also
define the normalized component density
\[
 p_i(x)=h_{j(i)}(x)\frac{P_i(x)^2}{\|c_i\|^2}.
\]
Recall that
\[
 H^2(q_i,p_i)
 \leq 2 \epsilon_0^2.
\]
Let us encode these component densities in our matrix family.
For each $j\in[J]$, set
\[
 A_j^*
 =
 \sum_{i:j(i)=j}\lambda_i
 \frac{c_ic_i^\top}{\|c_i\|^2}.
\]
Each summand is PSD and has trace $\lambda_i$. Consequently,
\[
 \tr(A_j^*)=\sum_{i:j(i)=j}\lambda_i,
 \qquad
 \sum_j\tr(A_j^*)=1,
\]
so $A^*\in\mathcal A$. Moreover, let us set
\[
 r_{A^\star}(x) = \sum_{j=1}^J h_{j}(x) v_j(x)^\top A_j^\star v_j(x)\,. 
\]
Hence, we have that
\[
 H^2(\mathcal M,r_{A^*})
 \leq 4\epsilon_0^2.
\]
We now have to argue about the quality of the mixture
\[
q_{A^\star} = (1-2\gamma) r_{A^\star} + \gamma h_{A^\star} + \gamma b.
\]
We will need two lemmas. By the choice of $A^\star,$ we have that $h_{A^\star}(x) = \sum_{i} \lambda_i h_{j(i)}.$ We can prove that
\begin{lemma}
\label{lem:logmoment}
It holds that 
\[
 \left\|\log_+\frac{\mathcal M}{h_{A^\star}}\right\|_{L^2(\mathcal M)}
 \leq
 1+
 O\left(\frac{v_Q^2}{\alpha^2} + \frac{v_\mu^2}{\alpha} + \frac{v_Q}{\alpha} +\sqrt\kappa\,\frac{v_\mu}{\sqrt{\alpha}}\right)
\]
where $\log_+t=\max(0,\log t)$ and $\kappa$ is the condition number $\beta/\alpha$.
\end{lemma}
For the proof, we refer to \Cref{logloss}.
The second lemma, which is shown in \Cref{KLHell}, says that if we can control the above log-loss as well as the Hellinger loss, we can actually get good KL divergence:
\begin{lemma}
\label{lem:floor}
Let $q,p,h,b$ be probability densities, and set
\[
 H^2=\int(\sqrt q-\sqrt p)^2,
 \qquad
\left\|\log_+(q/h)\right\|_{L^2(q)} \leq L < \infty.
\]
For $0<\gamma\leq1/4$,
\begin{equation}
 \mathrm{KL}\bigl(q\parallel(1-2\gamma)p+\gamma h+\gamma b\bigr)
 \leq
 4\gamma+\bigl(5+4\log(1/\gamma)\bigr)H^2+2HL.
 \label{eq:paper-floor}
\end{equation}
\end{lemma}

Applying \Cref{lem:logmoment} and \Cref{lem:floor}, we obtain
\[
 \mathrm{KL}(\mathcal M  \parallel q_{A^*})
 \leq
 4\gamma
 +4\bigl(5+4\log(1/\gamma)\bigr)\epsilon_0^2
 +4 \epsilon_0 L,
\]
where $L$ is the log-loss bound in $L^2(\mathcal M)$.
It remains to choose the approximation accuracy. For the rest of
the section, fix target accuracy $\varepsilon\in(0,1)$. Let us set
\begin{equation}
 \gamma = \frac{\varepsilon^2}{64},\qquad
 \epsilon_0 =\frac{\varepsilon^2}{256L}.
 \label{eq:paper-tolerances}
\end{equation}
This means that
\begin{equation}
 \mathrm{KL}( \mathcal M  \parallel q_{A^*})\leq\varepsilon^2/8.
 \label{eq:paper-witness-kl}
\end{equation}
This proves the existence of the desired solution.

\subsection{Uniform convergence and optimization}

Given independent samples $X_1,\ldots,X_n\sim \mathcal M  $, write
\[
 \mathcal L(A)=\E_q\ell_A(X),\qquad
 \mathcal L_n(A)=\frac1n\sum_{i=1}^n\ell_A(X_i).
\]
Note that the number of parameters in our density class is $O(J m^2)$ (since we have $J$ matrices) and let $B = \log(Jm/\gamma)$ be the regime of the bounds of $\ell_A$ (since $-\log (Jm) \leq \ell_A(x) \leq \log(1/\gamma))$.  We have the following uniform convergence bound: 
\begin{lemma}
\label{lem:uniform-loss}
Let $G = (Jm)^{3/2}/\gamma$ be the Lipschitz constant of $\ell_A$ with respect to $A$.
For any $\zeta,\delta\in(0,1)$, if
\begin{equation}
 n\geq\frac{2B^2}{\zeta^2}
       \left[J m^2 \log\left(1+\frac{8G}{\zeta}\right)
                         +\log\frac2\delta\right],
 \label{eq:paper-sample-bound}
\end{equation}
then, with probability at least $1-\delta$,
\[
 \sup_{A\in\mathcal A}|\mathcal L_n(A)-\mathcal L(A)|\leq\zeta.
\]
\end{lemma}
The proof of this result is immediate by standard union bounds on a bounded loss where the set $\mathcal A$ admits a $\zeta$-net (Lipschitz continuity of $\ell_A$ gives that we can construct a $\zeta$-net of size $(1+ 8G/\zeta)^{Jm^2}$).

To compute an empirical minimizer, we use projected gradient descent on the empirical objective with learning rate $2/(G\sqrt{T})$ and return the empirical average. The projection is the Frobenius projection onto $\mathcal A$. This yields
\[
 F_n(\widehat A)-\min_{A\in\mathcal A}F_n(A)
 \leq\frac{2G}{\sqrt T}.
\]

On the event in \Cref{lem:uniform-loss}, the returned point satisfies
\[
 \mathcal L(\widehat A)\leq\mathcal L(A^*)+3\zeta.
\]
Consequently
\begin{equation}
 \mathrm{KL}(\mathcal M \parallel q_{\widehat A})
 \leq\varepsilon^2/8+3\zeta
 =5\varepsilon^2/16<\varepsilon^2.
 \label{eq:paper-learned-kl}
\end{equation}

\section{Putting the algorithm together}\label{sec:assembly}
In this section, we discuss how to combine all the ingredients in the case where the instance is well-conditioned. The full proofs appear in \Cref{sec:condition-number,sec:improve}. First, assume that we
apply some crude-estimation list construction that works with failure probability $\delta/2$. This process will output a list of $J$ Gaussians, where $k$ of those are crude estimates of the true components and whose covariance eigenvalues lie in $[\alpha,\beta]$. The approximation errors (where we pair $i \in [j]$ with $j = j(i) \in [J]$) are respectively
\[
\|\mu_i-\nu_j\|\leq v_{\mu} ,\qquad
 \|Q_i-S_j \|_F
 \lesssim v_Q
\]
Given this approximation values, we can control the degree of the approximating polynomial by \Cref{lem:gaussian-root-polynomial} with desired accuracy $\epsilon_0$
\[
 D\leq O(\kappa\log(1/\varepsilon_0) + \kappa \frac{v_Q^2}{\alpha^2} + v_\mu^2/\alpha ).
\]
Also, the reference list has size $J$.

Let us now condition on the event that the crude-estimation algorithm works successfully. Then using \Cref{sec:learning} we can guarantee that there is a solution to the convex objective, based on the class of \Cref{eq:paper-model}, with KL divergence at most $O(\varepsilon^2)$.
For this, we take $\gamma = O(\epsilon^2)$ and the accuracy $\epsilon_0 = O(\epsilon^2/\Delta^3)$.
The uniform convergence and optimization bounds in \Cref{sec:learning} add at most $O(\varepsilon^2)$ to this KL divergence. Thus, with probability at least $1-\delta$, the likelihood objectives finds a matrices $\widehat A$ so that the learned density satisfies $\mathrm{KL}(\mathcal M \parallel  q_{\widehat A}) \leq\varepsilon^2$. 
The runtime of the whole procedure is $T_{\mathrm{crude}} + \poly(J, d^D, 1/\epsilon, \log(1/\delta))$, where $T_{\mathrm{crude}}$ is the time to get the crude estimates. 
This completes the proof.

\printbibliography

\appendix

\section{The weighted Hermite identity}
\label{sec:weighted-identity}

In this section, we give a self-contained derivation of
\eqref{eq:weighted-root-identity}, which can also be traced in \cite{shim2026parameter}. Recall that
\[
 f(y)=\sqrt{\frac{\varphi_{\mu',Q'}(y)}{\varphi_d(y)}},
 \qquad
 \kappa^{-1}I_d\preceq Q'\preceq\kappa I_d,
 \qquad \kappa\geq1.
\]
Let us also write its Hermite expansion as
$
 c_\xi=\E_{\varphi_d}[f H_\xi].
$
We are interested in controlling the moment
\[
S_\rho=\sum_\xi\rho^{|\xi|}c_\xi^2
\]
for some value of $\rho$. We remark that
$S_1=\|f\|_{L^2(\varphi_d)}^2=1$. For convenience, let us restate the desired identity.
\begin{claim*}
Let $\rho = 1 + 1/(2\kappa)$.
Then $S_\rho$ is finite and
$
 S_\rho
 =
 \det(I_d-\eta W)^{-1/2}
 \exp\left(
 \frac{1}{4\kappa}(\mu')^\top
 \bigl(2I_d-\frac{1}{2\kappa}(Q'-I_d)\bigr)^{-1}\mu'
 \right),
$
where $
 W=(Q'-I_d)(Q')^{-1}(Q'-I_d)$ and $
 \eta=\frac{\rho^2-1}{4}.$
\end{claim*}

We first work with a general $\rho>0$ and specialize to the
above choice at the end. Define
\[
 B=(Q'-I_d)(Q'+I_d)^{-1},
 \qquad
 b=(Q'+I_d)^{-1}\mu',
 \qquad
 C=\E_{\varphi_d}f>0.
\]
Standard Gaussian manipulation gives:
\begin{claim}
\label{claim:weighted-gaussian-tilt}
It holds that
\[
f(y)\varphi_d(y)=C\,\varphi_{b,I_d+B}(y).
\]
\end{claim}

\begin{proof}
Completing the square in $f\varphi_d$ gives a Gaussian
with covariance
\[
 2Q'(Q'+I_d)^{-1}=I_d+B
\]
and mean $(Q'+I_d)^{-1}\mu'=b$. Its total mass is $C$.
\end{proof}

Now we can invoke the Hermite generating function
\begin{equation*}
 \label{eq:hermite-generating}
 e^{z^\top y-z^\top z/2}
 =
 \sum_\xi H_\xi(y)\frac{z^\xi}{\sqrt{\xi!}}.
\end{equation*}
Multiplying by $f$ and integrating we get 
\[
 F(z) = \E_{\varphi_d}
 \left[f(Y)e^{z^\top Y-z^\top z/2}\right]
 =
 C\exp\left(\frac12z^\top Bz+b^\top z\right)
 =
 \sum_\xi c_\xi\frac{z^\xi}{\sqrt{\xi!}}.
\]
The last identity follows by the Hermite generating function. The second equality follows by using \Cref{claim:weighted-gaussian-tilt} and using the fact that $\E_{Y \sim \mathcal N(b,\Sigma)}[e^{z^\top Y}] = \exp(b^\top z + \frac{1}{2} z^\top \Sigma z).$

Thus the Taylor coefficients of $F$ give the Hermite coefficients of $f$ and we have expressed $F$ in two equivalent ways (as the Taylor expansion with coefficients $c_\xi$ and as an exponential of a quadratic).

The first observation is that $S_\rho$ is tightly connected with $F(\sqrt{\rho} z),$ which is equal to (by definition)
\[
F(\sqrt{\rho} z) = \sum_{\xi} 
\rho^{|\xi|/2} c_\xi \frac{z^\xi}{\sqrt{\xi!}}
\]
Note that the squared sum of the coefficients of $F(\sqrt{\rho} z)$ is exactly $S_\rho$.

Given that, our plan is to find a function $g_\rho$ that 
 has these as its Hermite coefficients. If we can find that function, Parseval's theorem will identify $S_\rho$ with its squared $L^2(\phi_d)$ norm since if $g_\rho = \sum_{\xi} \rho^{|\xi|/2} c_\xi H_\xi$, then $\|g\|^2_{L^2(\phi_d)} = S_\rho$. Here, we need the condition $\rho \|B\|_{\mathrm{op}} < 1$.

We will now use the closed-form expression for $F$. By the above formulas, we also have that
\[
F(\sqrt\rho z) =
 C\exp\left(
 \frac{\rho}{2}z^\top Bz+\sqrt\rho\,b^\top z
 \right)\,.
\]
Hence if we choose $g_\rho(y)$ (based on a generalization of \Cref{claim:weighted-gaussian-tilt})
to be
\[
 g_\rho(y)
 =
 C\,\frac{\varphi_{\sqrt\rho\,b,I_d+\rho B}(y)}
          {\varphi_d(y)}\,,
          \]
          we can write its Hermite generating function as
         $F(\sqrt{\rho} z)$.
    The key observation is now that
    \[
    \|g_\rho\|^2_{L^2(\phi_d)}
    = \sum_\xi \rho^{|\xi|} c_\xi^2 = S_\rho\,.
    \]
To see this, we will use Parseval's theorem. Note that
\[
c_\xi = \E_{\phi_d} f H_\xi,~~ F(z) = \E_{\phi_d}[f(Y) e^{z^\top Y - z^\top z/2}].
\]
Now define 
\[
G_\rho(z) = \E_{\phi_d}[g_\rho(Y) e^{z^\top Y - z^\top z /2}]
\]
Since, by definition, $g_\rho \phi_d = C \phi_{\sqrt{\rho}b, I_d + \rho B}$, we can write
\[
G_\rho(z) = C \cdot \E_{Y \sim \mathcal N(\sqrt{\rho}b, I_d + \rho B)}[e^{z^\top Y - z^\top z /2}] = C \cdot \exp(\sqrt{\rho} b^\top z + \frac{\rho}{2} z^\top B z) = F(\sqrt{\rho} z)
\]
Now the key identity, by analyzing the coefficients, is that
\[
\rho^{|\xi|/2} c_\xi = \E_{\phi_d}[g_\rho H_\xi]~~\forall \xi 
\]
That is the Hermite coefficients of $g_\rho$ are the Taylor coefficients of $F(\sqrt{\rho} z)$. Hence, by Parseval:
  \[
    \|g_\rho\|^2_{L^2(\phi_d)}
    = \sum_{\xi \in \mathbb N_0^d} \rho^{|\xi|} c_\xi^2 = S_\rho\,.
    \]
    
This is the central part of the argument since we have managed to represent the weighted Hermite coefficient sum as a function norm. To prove the next lemma, we will make use of the structure of the function $g_\rho$ and use Gaussian integrals to compute $S_\rho$.

\begin{claim}
\label{claim:weighted-energy-b}
Let $b,B$ as above.
For every $\rho>0$ satisfying
$\rho\|B\|_{\mathrm{op}}<1$, the sum $S_\rho$ is finite and
\begin{equation}
 \label{eq:weighted-b-form}
 S_\rho
 =
 C^2\det(I_d-\rho^2B^2)^{-1/2}
 \exp\left(
 \rho b^\top(I_d-\rho B)^{-1}b
 \right).
\end{equation}
\end{claim}

\begin{proof}
By definition of $g_\rho$, we have that
\[
S_\rho = \|g_\rho\|^2_{L^2(\phi_d)}
= \int C^2 \frac{\phi_{\sqrt{\rho}b, I_d + \rho B}^2(y)}{\phi_d(y)} dy
\]
We now need the following identity, whose proof is omitted since it is standard algebraic manipulation.

\begin{claim}
\label{claim:weighted-gaussian-integral}
For every $m\in\R^d$ and $0\prec V\prec2I_d$,
\begin{equation}
 \label{eq:gaussian-square-integral}
 \int_{\R^d}
 \frac{\varphi_{m,V}(y)^2}{\varphi_d(y)}\,dy
 =
 \det\bigl(V(2I_d-V)\bigr)^{-1/2}
 \exp\left(m^\top(2I_d-V)^{-1}m\right).
\end{equation}
\end{claim}
We now set $m = \sqrt{\rho} b$ and $V = I_d + \rho B$, which immediately yields \Cref{eq:weighted-b-form}. The condition $\rho \|B\|_{op} < 1$ ensures that $V$ lies between 0 and $2 I_d$ and also that $S_\rho < \infty$.
\end{proof}
Now note that we can remove the term $C^2$ from $S_\rho$ by normalizing with $S_1 =1$. The remaining simplifications are purely algebraic and lead to the following claim.

\begin{claim}[Eliminating the normalization constant]
\label{claim:weighted-energy-normalized}
Whenever $\rho>0$ and $\rho\|B\|_{\mathrm{op}}<1$,
\[
 S_\rho
 =
 \det\left(I_d-\frac{\rho^2-1}{4}W\right)^{-1/2}
 \exp\left(
 \frac{\rho-1}{2}(\mu')^\top
 \bigl(2I_d-(\rho-1)(Q'-I_d)\bigr)^{-1}\mu'
 \right).
\]
\end{claim}
\begin{proof}
For the determinant factor, use
\[
 (I_d-\rho^2B^2)(I_d-B^2)^{-1}
 =
 I_d-\frac{\rho^2-1}{4}W.
\]
For the exponential factor, use
\[
 \rho b^\top(I_d-\rho B)^{-1}b
 -
 b^\top(I_d-B)^{-1}b
 =
 \frac{\rho-1}{2}(\mu')^\top
 \bigl(2I_d-(\rho-1)(Q'-I_d)\bigr)^{-1}\mu'.
\]
Both identities follow by diagonalizing $Q'$.
Indeed, an eigenvalue $\theta$ of $Q'$ corresponds to
$s=(\theta-1)/(\theta+1)$ in $B$, and
\[
 \frac{1-\rho^2s^2}{1-s^2}
 =
 1-\frac{\rho^2-1}{4}
       \frac{(\theta-1)^2}{\theta},
\]
while
\[
 \frac{1}{(\theta+1)^2}
 \left(
 \frac{\rho}{1-\rho s}-\frac{1}{1-s}
 \right)
 =
 \frac{\rho-1}
      {2\bigl(2-(\rho-1)(\theta-1)\bigr)}.
\]
Substituting these identities proves the claim.
\end{proof}
Finally, let use set $\rho = 1 + 1/(2\kappa)$ and observe that \[
 \rho\|B\|_{\mathrm{op}}
 \leq
 \left(1+\frac1{2\kappa}\right)
 \frac{\kappa-1}{\kappa+1}
 <1.
\]
\Cref{claim:weighted-energy-normalized} applies.
Since $(\rho-1)/2=1/(4\kappa)$, it gives the desired formula of
\Cref{eq:weighted-root-identity}.

\subsection{Controlling the log-loss of crude estimates}\label{logloss}
Recall that $h_{j(i)}$ are the crude estimates for the true components.
\begin{lemma}
Fix $\kappa = \beta/\alpha$ and assume that the instances are well-conditioned.
Let
$
 h_{\rm good}=\sum_i\lambda_i h_{j(i)}$.
Then
\[
 \left\|\log_+\frac {\mathcal M}{h_{\rm good}}\right\|_{L^2(\mathcal M)}
 \leq
 1+
 O(\frac{v_Q^2}{\alpha^2} + \frac{v_\mu^2}{\alpha} + \frac{v_Q}{\alpha} +\sqrt\kappa\, \frac{v_\mu}{\sqrt{\alpha}})
\]
where $\log_+t=\max(0,\log t)$.
\end{lemma}

\begin{proof}
We first prove the bound for one matched Gaussian pair, and then
establish the bound for the mixture.
Let $g=\N(\mu,Q)$ and $h=\N(\nu,S)$ be any matched pair, where $h$ is a crude estimate of $g$. We have that
\[
 \alpha I\preceq Q,S\preceq\beta I,
 \qquad
 \|\mu-\nu \|\leq v_\mu,
 \qquad
 \|Q-S\|_F\leq v_Q.
\]

\begin{claim}
The KL divergence satisfies
\[
 \mathrm{KL}(g\parallel h)
 \leq \frac{v_Q^2}{4 \alpha^2}+\frac{v_\mu^2}{2 \alpha}.
\]
\end{claim}
This proof of this claim is standard and we skip it.

\begin{claim}
The matched pair satisfies
\[
 \left\|\log\frac gh\right\|_{L^2(g)}
 \leq 
 \mathrm{KL}(g\parallel h) + \frac{v_Q}{\sqrt{2} \alpha} + \sqrt{\kappa} \frac{v_\mu}{\sqrt{\alpha}}\,.
\]
\end{claim}

\begin{proof}
Let us write
\[
\log(g(x)/h(x))
=
\frac{1}{2}\log(\frac{\det(S)}{\det(Q)})
+\frac12 (x-\nu)^\top S^{-1} (x-\nu)
-
\frac12 (x-\mu)^\top Q^{-1} (x-\mu).
\]
Under $g$, write $X=\mu+Q^{1/2}Z$, where $Z\sim\N(0,I)$.
Then expanding the quadratic forms and replace $X$ by $Z$ gives
\[
 \log\frac{g(X)}{h(X)}
 =
 \frac{1}{2}
 (\log(\frac{\det(S)}{\det(Q)}) + (\mu-\nu)^\top S^{-1} (\mu-\nu))
 +
 \frac{1}{2}
 (Z^\top CZ)+\eta^\top Z
\]
where
\[
C=Q^{1/2}S^{-1}Q^{1/2}-I,
 \qquad
 \eta=Q^{1/2}S^{-1} (\mu - \nu).
\]
By the definition of KL, we can write
\[
 \log\frac{g(X)}{h(X)}
 =
 \mathrm{KL}(g\parallel h) +\frac12(Z^\top CZ-\tr C)+\eta^\top Z,
\]

The symmetric matrices $C$ and
$S^{-1/2}(Q-S)S^{-1/2}$ have the same eigenvalues. Hence
\[
 \|C\|_F
 =
 \|S^{-1/2}(Q-S)S^{-1/2}\|_F
 \leq \frac{\|Q-S\|_F}{\alpha}.
\]
Also,
\[
 \|\eta\|
 \leq\sqrt\kappa\, \frac{v_\mu}{\sqrt{\alpha}}.
\]
Combining these bounds gives the upper bound since
\[
\|\log(g/h)\|_{L^2(g)}
\leq 
\mathrm{KL}(g \parallel h)
+
\frac{1}{2}\sqrt{\E_{g}[(Z^\top C Z - \tr C)^2]}
+ \sqrt{\E_{g}[(\eta^\top Z)^2]}.
\]
Computing the Gaussian expectations above and applying the bounds gives the desired claim.
\end{proof}

\begin{claim}
For $\mathcal M=\sum_i\lambda_iq_i$ and
$h_{\rm good}=\sum_i\lambda_i h_{j(i)}$, it holds that 
\[
 \int\mathcal M\log_+^2\frac{\mathcal M}{h_{\rm good}}
 \leq
 \sum_i\lambda_i
 \int q_i\log_+^2\frac{q_i}{h_{j(i)}}.
\]
\end{claim}

\begin{proof}
Let us define
\[
 \pi_i(x)=\frac{\lambda_iq_i(x)}{\mathcal M(x)}.
\]
Then, we can write
$\frac{h_{\rm good}(x)}{\mathcal M(x)}
 =
 \sum_i\pi_i(x)\frac{h_{j(i)}(x)}{q_i(x)}.$
Jensen's inequality for $-\log$ gives
\[
 \log\frac{\mathcal M}{h_{\rm good}}
 \leq
 \sum_i\pi_i\log\frac{q_i}{h_{j(i)}}.
\]
Since $t\mapsto(\max\{0,t\})^2$ is convex and non-decreasing, we get
\[
 \log_+^2\frac{\mathcal M}{h_{\rm good}}
 \leq
 \sum_i\pi_i\log_+^2\frac{q_i}{h_{j(i)}}.
\]
Integrating and using
$\mathcal M(x)\pi_i(x)=\lambda_iq_i(x)$ proves the claim.
\end{proof}

Applying the componentwise bound to the last claim, we obtain
\[
 \int\mathcal M\log_+^2\frac{\mathcal M}{h_{\rm good}}
 \leq
 \sum_i\lambda_i
 \left\|\log\frac{q_i}{h_{j(i)}}\right\|_{L^2(q_i)}^2.
\]
Therefore
\[
 \left\|\log_+\frac{\mathcal M}{h_{\rm good}}
 \right\|_{L^2(\mathcal M)}
 \leq
 \frac{v_Q^2}{4\alpha^2}
 +\frac{v_\mu^2}{2\alpha}
 +\frac{v_Q}{\sqrt2\,\alpha}
 +\sqrt\kappa\, \frac{v_\mu}{\sqrt{\alpha}},
\]
which implies the stated bound.
\end{proof}

\subsection{From Hellinger to KL}
\label{KLHell}
The next lemma explains how to use the log-moment bound of the previous section and guarantee that our class of densities has a good solution in terms of KL (making the problem amenable to log-likelihood maximization). The lemma below holds in general, not necessarily for GMMs.

\begin{lemma}
Let $q,p,h,b$ be probability densities. Set
\[
 H^2 = \int(\sqrt q-\sqrt p)^2 ~~\mathrm{and}~~
 L=\left\|\log_+(q/h)\right\|_{L^2(q)}.
\]
Suppose that $L<\infty$. For $0<\gamma\leq1/4$,
\[ \mathrm{KL}\bigl(q \parallel (1-2\gamma)p+\gamma h+\gamma b\bigr)
 \leq
 4\gamma+\bigl(5+4\log(1/\gamma)\bigr)H^2+2HL.
\]
\end{lemma}

\begin{proof}
Let us write
$
 r=(1-2\gamma)p+\gamma h+\gamma b$ and $u=\sqrt{p/q}$
on the support of $q$. 
Let us also consider the part of the space $G=\{u\geq1/2\}$ where the ratio is large.
We have that 
\[
\mathrm{KL}\bigl(q \parallel (1-2\gamma)p+\gamma h+\gamma b\bigr)
= \int q \log(q/r) = \int_G q \log(q/r) + \int_{G^c} q \log(q/r)
\]
\begin{claim}
It holds that $\int_G q \log(q/r) \leq 4\gamma + 5H^2$.
\end{claim}

\begin{proof}
On the event $G,$ we have $u \geq 1/2$.
For $u\geq1/2$, the elementary inequality
$
 -2\log u\leq2(1-u)+4(1-u)^2
$
and the bound $r\geq(1-2\gamma)p$ give
\[
 \int_G q\log(q/r)
 \leq
 \int_G q \log \left(\frac{1}{1-2\gamma} \cdot \frac{q}{p} \right)
 \leq
 -q(G)\log(1-2\gamma)
 +2\int_G q(1-u)
 +4\int_G q(1-u)^2.
\]
To bound the linear term, we retain its sign. Since $1-u>0$
on $G^c$,
\[
 \int_G q(1-u)
 \leq\int q(1-u)
 =1-\int\sqrt{pq}
 =\frac{H^2}{2}.
\]
Moreover,
\[
 \int_G q(1-u)^2
 \leq\int(\sqrt q-\sqrt p)^2
 =H^2.
\]
Combining these inequalities with $q(G)\leq1$ and
$-\log(1-2\gamma)\leq4\gamma$ for $\gamma\leq1/4$
proves the claim.
\end{proof}

\begin{claim}
It holds that $
 \int_{G^c}q\log(q/r)
 \leq 
 4H^2\log(1/\gamma)+2HL.
$
\end{claim}
\begin{proof}
On $G^c$, we have that $(1-u)^2>1/4$. Consequently, we can bound
\[
 q(G^c)
 \leq 4 \int_{G^c}q(1-u)^2
 = 4 \int_{G^c} q(1-\sqrt{p/q})^2 
 \leq 4H^2.
\]
Using $r\geq\gamma h$, we obtain
\begin{align*}
 \int_{G^c}q\log(q/r)
 &\leq
 \int_{G^c} q \log(\frac{1}{\gamma} \cdot q/h)
 \leq
 q(G^c)\log(1/\gamma)
 +\int_{G^c}q\log_+(q/h)\\
 &\leq
 q(G^c)\log(1/\gamma)
 +\sqrt{q(G^c)}
   \left(\int q\log_+^2(q/h)\right)^{1/2}\\
 &\leq
 4H^2\log(1/\gamma)+2HL.
\end{align*}
The second inequality applies the Cauchy-Schwarz inequality.
\end{proof}
Adding the two contributions proves the result.
\end{proof}

\section{Sampling from the PSD density}
\label{sec:sampling}

In this section, we will construct an exact sampler for every fitted density $q_A$. Recall that $J$ is the length of the crude list, $m = \binom{d+D}{D}$ is the number of monomials and $M = m J$ is the total number of monomials.
\begin{claim}
\label{claim:sampler-fitted}
Every $q_A$ has an exact sampler with expected runtime
\begin{equation}
 O\left(
 J^2 \cdot \poly(d)^{O(D)}
 \right),
 \label{eq:paper-sampling-cost}
\end{equation}
\end{claim}

\begin{proof}
Independently repeat the following trial until acceptance:
draw $X\sim b$ using \Cref{claim:sampler-base}, and accept
with probability
\[
 \frac{q_A(X)}{Mb(X)}.
\]
The envelope $q_A\leq Mb$ makes this probability valid.
Standard rejection sampling
returns a point with density $q_A$, and each trial succeeds
with probability
\[
 \int b(x)\frac{q_A(x)}{Mb(x)}\,dx=\frac1M.
\]
Thus the expected number of trials is $M = O(J d^D)$ and each density ratio evaluation takes $O(J \cdot \poly(d)^{O(D)})$ operations.
\end{proof}
It now suffices to check how to sample from $b.$ Let us write $\mathcal I_D=\{\xi\in\mathbb Z_{\geq0}^d:|\xi|\leq D\}$ for the collection of monomials. Also, let
let $\varphi_v$ denote the centered Gaussian density with
variance $v$, and write $\varphi=\varphi_1$.
\begin{claim}
\label{claim:sampler-base}
The density
\[
 b(x)=\frac1{Jm}\sum_{j=1}^J\sum_{\xi\in\mathcal I_D}
       h_j(x)H_{j,\xi}(x)^2
\]
has an exact sampler with expected runtime
$
 O(d^2+D^2+\log(2J))
$.
\end{claim}

\begin{proof}
To sample from $b$, first
draw component $j\in[J]$ and 
monomial
$\xi = (\xi_1,...,\xi_d) \in\mathcal I_D$ independently
and uniformly at random. 
Draw independent coordinates
\[
 Z_r\sim h_{\xi_r}^2\varphi,
 \qquad r=1,\ldots,d,
\]
using \Cref{lem:hermite-sampler}, and return
$X=\nu_j+S_j^{1/2}Z$.
Conditioned on $(j,\xi)$, the output density is
$h_jH_{j,\xi}^2$. The whole process takes the promised time in expectation.
\end{proof}

Finally, we can sample from each component of $b$ as follows. Recall that $h_n(z)=\frac{\mathrm{He}_n(z)}{\sqrt{n!}}.$ We will need the next fact, whose proof is omitted (see also \cite{devroye2026note} and \hyperlink{https://dlmf.nist.gov/18.18}{https://dlmf.nist.gov/18.18}).
\begin{proposition}
\label{lem:hermite-sampler}
For every $n\geq1$,
\[
 h_n(z)^2\varphi(z)
 \leq3(n+1)\varphi_{2n+1}(z),
 \qquad z\in\mathbb R.
\]
\end{proposition}
This allows to sample from the left-hand side density 
by rejection sampling from $\N(0,2n+1)$ to produce a sample from
$h_n^2\varphi$ using exactly $O(n)$ tests in expectation
and $O(n^2)$ expected operations.

\section{The proof of \Cref{gmm}}
\label{sec:condition-number}
{In this section, we use a different crude list estimator inspired by list-decodable learning that removes the need for a condition number assumption as well as the need for the radius $R$.}
In this way, to can finish the proof of \Cref{gmm}.

Our starting point is the work of \citet{ivkov2022list} that give the following black-box routine:  Given an $a$-fraction
of Gaussian inliers in the strong-contamination model, an algorithm using $d^{\poly(1/a)}$ samples and
time produces $2^{\poly(1/a)}$ parameter candidates. With probability at least 0.99, one candidate has
parameter distance at most $\Delta = \poly(1/a)$ from the target, where $\Delta$ is a known upper bound provided by the theorem.

\begin{lemma}
[Implied by \cite{ivkov2022list}]
\label{lem:crude-list2}
Let
$
 \mathcal M=\sum_{i=1}^k\lambda_i\mathcal N(\mu_i,Q_i)
$
be a mixture on $\mathbb R^d$, where $Q_i\succ0$, and suppose
a lower bound $\lambda_i\geq\lambda_{\min}>0$ is known.
There is a parameter
$
 \Delta= \poly(1/\lambda_{\min})\geq 1
$
such that the following holds. For every $\delta\in(0,1/2)$, there is an algorithm that outputs a list
\[
 \mathcal H=\{h_j=\mathcal N(\nu_j,S_j):j\in[J]\},
 \qquad S_j\succ0,
\]
such that, with probability at least $1-\delta$, every component
$i \in [k]$ has a reference $j(i)$ satisfying
\[
 \Delta^{-1}I_d\preceq 
S_{j(i)}^{-1/2}Q_iS_{j(i)}^{-1/2}
 \preceq\Delta I_d,
 \qquad
 \|S_{j(i)}^{-1/2}Q_iS_{j(i)}^{-1/2} -I_d\|_F\leq\Delta,
 \qquad
 \|
 S_{j(i)}^{-1/2}(\mu_i-\nu_{j(i)})\|^2\leq\Delta(1+\Delta).
\]
The sample complexity and running time are at most
\[
 (d+1)^{\poly(1/\lambda_{\min})}
 \log\frac1{\lambda_{\min}\delta},
\]
and the list size is at most
\[
 J\leq
 2^{\poly(1/\lambda_{\min})}
 \log\frac1{\lambda_{\min}\delta}.
\]
\end{lemma}

\begin{remark}
Throughout, we work in the extended real-RAM model of
\Cref{remark:ram}, with unit-cost arithmetic, comparisons, square roots,
exponentials, and logarithms.
We note that the running time of \cite{ivkov2022list} is formally established in
the word-RAM model and depends polynomially on the bit complexity
of the input and the unknown covariance matrix (see \cite[Theorem 8.6]{ivkov2022list}).
To circumvent this issue, we use
adaptive whitening and Gaussian smoothing to reduce the estimation
problem to bounded-precision instances of
\cite[Theorem~8.6]{ivkov2022list} (see \Cref{lemma:fix-ram}).
Consequently, our end-to-end arithmetic complexity is independent
of the bit complexity of the unknown mixture parameters.
\end{remark}

\begin{proof}
We apply the list-decodable Gaussian estimator of
\cite[Definition~1.3 and Theorem~1.4]{ivkov2022list}
with inlier fraction $a=\lambda_{\min}/2$. Let us fix a component $i \in [k]$. The idea is that we will use the list-decodable algorithm multiple times, where for each call, samples from the $i$-th component will be the clean samples (for some $i)$ and all the remaining samples are corruptions.  Since $\lambda_i \geq \lambda_{\min}$, a Chernoff
bound ensures that a sufficiently large sample contains at
least an $a$ fraction of observations from this component,
with high probability.
Finally, we output as a joint list the union of the $k$ lists.

To control the fraction of $q_i$ examples, we imagine first drawing $m$ i.i.d. examples from $q_i$. Then we perform the following operation: independently from these samples, draw components labels $L_1,...,L_m$ with $\Pr[L_t = j] = \lambda_j$.
For each position $t$ of the $m$ samples, if $L_t = i$, keep the sample otherwise replace the sample with a draw from $q_{L_t}$. Let $Y_1,...,Y_m$ the obtained sample. This has law according to $\mathcal M$ and the number of indices associated with component $i$ is a Binomial distribution $\mathrm{Bin}(m, 
\lambda_i)$. By a Chernoff bound, the probability that fewer than $am = \lambda_{\min} m/2$
latent observations are retained is at most
$
 \exp(-\lambda_{\min}m/8).
$

Choose $m$ large enough for the list-decodable estimator and
so that this probability is at most $0.01$. Conditioned on this event, we apply the list-decodable algorithm for the component $i$. Let us also condition on the event that the algorithm succeeds. Let $E_i$ be the good event that at least
$a m=(\lambda_{\min}/2)m$ examples come from component $i$,
and choose $m$ so that $\Pr(E_i^c)\leq0.01$.
Let $G_i$ denote the event that the output list contains a
reference satisfying the relative spectral, Frobenius, and
mean bounds in the lemma for component $i$.
Conditional on $E_i$, the list-decodable guarantee gives
$\Pr(G_i^c\mid E_i)\leq0.01$. Therefore,
\[
 \Pr(G_i^c)
 \leq \Pr(E_i^c)+\Pr(G_i^c\mid E_i)
 \leq0.02.
\]

To obtain this guarantee simultaneously for all components,
run the estimator on $s$ independent sample blocks, using
independent internal randomness, and take the union of the
resulting lists. For each fixed component $i$, independence
across repetitions implies
\[
 \Pr(\text{every repetition misses component }i)
 \leq(0.02)^s.
\]
A union bound over the $k$ components now gives
\[
 \Pr(\text{some component has no suitable reference})
 \leq k(0.02)^s
 \leq\delta,
\]
provided that
\[
 s\geq
 \left\lceil\frac{\log(k/\delta)}{\log 50}\right\rceil.
\]
Thus the union list contains a suitable reference for every
component with probability at least $1-\delta$.
Each repetition runs the same estimator on unlabeled mixture
samples; the component index is used only in the analysis.
The sample complexity, running time, and list size increase
by a factor of $s=O(\log(k/\delta))$, which is at most
$O(\log(1/(\lambda_{\min}\delta)))$.

Let us now analyze the obtained guarantees in the good event for each component. 

\begin{proposition}[List-decodable Gaussian estimation
{\cite[Definition~1.3 and Theorem~1.4]{ivkov2022list}}]
\label{lem:ik-list-decodable}
Fix an inlier fraction $a\in(0,1)$.
Let $X_1,\ldots,X_m$ be i.i.d.\ samples from an unknown
Gaussian $\mathcal N(\mu,Q)$ on $\mathbb R^d$, where $Q\succ0$.
Suppose that $Y_1,\ldots,Y_m$ are obtained by replacing at most
$(1-a)m$ of these observations by arbitrary points.

There is an algorithm that, given $a$ and $Y_1,\ldots,Y_m$,
provided that
\[
 m\geq(d+1)^{\operatorname{poly}(1/a)},
\]
runs in $m^{\operatorname{poly}(1/a)}$ time
and outputs a list
\[
 \mathcal L=\{(\nu_j,S_j):j\in[J_0]\},
 \qquad
 J_0\leq2^{\operatorname{poly}(1/a)}.
\]
With probability at least $0.99$, over the clean sample and the
algorithm's internal randomness, the list contains a candidate
$(\nu,S)$ with $S\succ0$ satisfying the following three bounds
simultaneously, for $\Delta=\operatorname{poly}(1/a)\geq1$:
\begin{enumerate}
 \item \textbf{Relative spectral approximation:}
 \[
  \Delta^{-1}S\preceq Q\preceq\Delta S.
 \]

 \item \textbf{Relative Frobenius approximation:}
 \[
  \left\|S^{-1/2}QS^{-1/2}-I_d\right\|_F\leq\Delta.
 \]

 \item \textbf{Directional mean approximation:}
 \[
  \langle\mu-\nu,v\rangle^2
  \leq\Delta\,v^\top(Q+S)v
  \qquad\text{for every }v\in\mathbb R^d.
 \]
\end{enumerate}
\end{proposition}
We use this result as follows. Set $a=\lambda_{\min}/2$, so that
$\Delta=\operatorname{poly}(1/\lambda_{\min})$, and write
\[
 Q'=S^{-1/2}QS^{-1/2},
 \qquad
 \mu'=S^{-1/2}(\mu-\nu).
\]
The spectral and Frobenius guarantees give
\[
 \Delta^{-1}I_d\preceq Q'\preceq\Delta I_d,
 \qquad
 \|Q'-I_d\|_F\leq\Delta.
\]
Moreover, the directional mean guarantee is equivalent to
\[
 (\mu-\nu)(\mu-\nu)^\top\preceq\Delta(Q+S).
\]
Conjugating by $S^{-1/2}$ yields
\[
 \mu'(\mu')^\top\preceq\Delta(I_d+Q').
\]
Taking operator norms therefore gives
\[
 \|\mu'\|^2
 \leq\Delta\|I_d+Q'\|_{\mathrm{op}}
 \leq\Delta(1+\Delta),
\]
which is the relative mean bound used in our approximation.
\end{proof}

Given the above guarantee, we can essentially replace the polynomial approximation guarantee that used condition numbers immediately with the above relative parameter bounds.
\begin{lemma}[Polynomial approximation under relative parameter bounds]
\label{lem:gaussian-root-polynomial-new}
Let $q=\mathcal N(\mu,Q)$ and $h=\mathcal N(\nu,S)$,
where $Q,S\succ0$.
Set $Q' = S^{-1/2} Q S^{-1/2}$.
Suppose that, for some $K\geq1$,
\[
 K^{-1} I_d
 \preceq Q' 
 \preceq K I_d,
\]
and define
\[
F = \|Q' - I_d\|_F,
 \qquad
 U = \|S^{-1/2}(\mu-\nu)\|.
\]
For every integer $D\geq0$, there exists a polynomial $P_D$
of total degree at most $D$ such that
\[
 \mathbb E_{h}
 \left[
   \left(P_D -\sqrt{\frac{q}{h}}\right)^2
 \right]
 \leq
 \exp\left(
   \frac5{16}F^2+\frac{U^2}{6K}-\frac{D+1}{3K}
 \right).
\]
\end{lemma}
In particular, for any $\eta\in(0,1)$, the condition
\[
 D+1\geq
 \frac{15}{16}KF^2+\frac12U^2+6K\log(1/\eta)
\]
ensures that the polynomial gives
\[
 \left\|P_D-\sqrt{q/h}\right\|_{L^2(h)}\leq\eta.
\]

\begin{proof}
The proof follows the same steps as the one with the conditional numbers. Let us write
\[
 y=S^{-1/2}(x-\nu),\qquad
 Q'=S^{-1/2}QS^{-1/2},\qquad
 \mu'=S^{-1/2}(\mu-\nu).
\]
Then
\[
 K^{-1}I_d\preceq Q'\preceq KI_d,
 \qquad
 \|Q'-I_d\|_F=F,
 \qquad
 \|\mu'\|=U.
\]
Now we can do exactly the same steps as in the proof of \Cref{lem:gaussian-root-polynomial} but using the parameters $K,F,U$. 
\end{proof}

Now, we can
apply the approximation lemma to every matched pair recovered from the list-decodable process with parameters
$K=\Delta$, $F\leq\Delta$, and
$U^2\leq\Delta(1+\Delta)$.
This gives a polynomial approximation degree $O(\Delta^3 + \Delta \log(1/\eta))$ that achieves accuracy $\eta$, where $\Delta = \poly(1/\lambda_{\min}$).

Having the crude estimations and the structural polynomial approximation result, we can work with the  PSD construction. Here we set up exactly the same objective and run the same arguments. The only changes are needed in claims that contain the assumption $\alpha I \preceq S,Q \preceq \beta I$, which now becomes only \emph{relative} well-conditionedness (see \Cref{lem:ik-list-decodable}). Inspecting the proof of the argument, the only claim that needs adaptation is the proof of  
\Cref{lem:logmoment}, which can be restated as follows:
\begin{lemma}
Let $q=\mathcal N(\mu,Q)$ and $h=\mathcal N(\nu,S)$,
where $Q,S\succ0$.
Set $Q' = S^{-1/2} Q S^{-1/2}$.
Suppose that, for some $K\geq1$,
\[
 K^{-1} I_d
 \preceq Q' 
 \preceq K I_d,
\]
and define
\[
F = \|Q' - I_d\|_F,
 \qquad
 U = \|S^{-1/2}(\mu-\nu)\|.
\]
Then 
\[
\|\log_+\frac{g}{h}\|_{L^2(g)}
\leq 
\|\log\frac{g}{h}\|_{L^2(g)}
\leq 
\frac{K}{4} F^2 + \frac{1}{2} U^2 + \frac{F}{\sqrt{2}} + \sqrt{K} U.
\]
\end{lemma}
This lemma, which is now expressed in the
relative coordinates and going from a single Gaussian to the mixture, gives
\[
 \left\|\log_+\frac{\mathcal M}{h_{\rm good}}\right\|_{L^2(\mathcal M)}
 \lesssim \Delta^3,
 \qquad
 h_{\rm good}=\sum_i\lambda_i h_{j(i)}.
\]
Choose $\gamma=\varepsilon^2/64$ and
$\eta = \varepsilon^2/C \Delta^3$ for some absolute constant $C$.
It then suffices to take
$D=O(\Delta^3+\Delta\log(1/\varepsilon))$.
Using fresh samples for likelihood fitting and failure budget
$\delta/2$ in each stage, the same uniform-convergence and
optimization arguments give KL error at most $\varepsilon^2$.
Since $N=\binom{d+D}{D}\leq(d+1)^D$, the resulting sample
complexity and running time are
\[
 (d+1)^{\operatorname{poly}(1/\lambda_{\min})
                    (1+\log(1/\varepsilon))}
 \operatorname{poly}\bigl(\log(1/\delta)\bigr).
\]
The same bound holds for the expected time to generate a sample from the obtained density.

\subsection{Removing dependence on bit-complexity}
\begin{remark}
\label{lemma:fix-ram}
We briefly sketch the argument of removing the dependence on the bit-complexity.
First, we draw a sufficiently large ''pilot'' sample and whiten it so that its
empirical mean is zero and its empirical covariance is the identity.
In these coordinates, every component has bounded mean and maximum
eigenvalue, although its minimum eigenvalue may still be arbitrarily
small. We now transform a fresh batch of samples using the same affine
map $T$ and add independent Gaussian noise $\mathcal N(0,\tau I)$, for a
sufficiently small $\tau=1/\operatorname{poly}(d,1/\lambda_{\min})$.
The resulting components have covariances bounded below by $\tau I$.
Consequently, their parameters can be approximated by bounded-precision
rationals with negligible total variation error over the entire batch,
allowing us to invoke \cite[Theorem~8.6]{ivkov2022list}.

Consider a candidate $(\nu,S)$ that approximates a smoothed component
$\mathcal N(\mu,Q+\tau I)$, and let
$\Delta=\operatorname{poly}(1/\lambda_{\min})$ denote the approximation
factor. There are two cases.

\begin{itemize}
    \item If $S\succeq 4\Delta\sqrt d\,\tau I$, then
    \[
        \|S^{-1/2}(\tau I)S^{-1/2}\|_F
        \le \frac{1}{4\Delta}.
    \]
    Thus, removing the smoothing perturbation preserves the desired
    parameter guarantees up to constant factors, and we return the
    candidate in the original coordinates.

    \item Otherwise, we obtain a unit vector $v$ along which the
    candidate has very small variance. The relative covariance and
    mean guarantees imply that the original component is concentrated
    in a thin slab
    \[
        \{x:|\langle v,x-\nu\rangle|\le w\},
    \]
    for a suitably chosen inverse-polynomial width $w$.
    We retain the observations inside this slab, whiten them
    again, and recurse using fresh samples from the original mixture.
\end{itemize}

Suppose our current affine map is $T$, and Ivkov–Kothari returns a candidate
$
\mathcal N(\nu,S)
$
with a small eigenvalue along some unit vector $v$. First, we restrict the sample to observations satisfying $|v, T(X_i) - v| \leq w$. Then, we compute the empirical mean and covariance $\widehat\mu,\widehat\Sigma$ of the retained transformed observations, leverage filtering. This gives us a new affine map $T'(x) = \widehat{\Sigma}^{-1/2}(T(x)-\widehat\mu$). We then run Ivkov–Kothari again on fresh observations $Y = T'(X) + \sqrt{\tau} Z$. The new transformation automatically magnifies directions in which the retained observations have small variance.

The above process leads to a refinement tree, where, at each node, we keep the set $I$ of surviving pilot observations and the affine transformation $T$ obtained by whitening these observations. At each node, we run Ivkov–Kothari and obtain a list of candidates; note that each candidate of the list (of size at most $2^{\poly(1/\lambda_{\min}}$) generates at most 1 child.

Fix a target component $i$. The idea is to show that there exists a branch of the refinement tree along which we eventually obtain a good approximation to component $i$.

The key observation is that each refinement effectively eliminates
one of the other components.
To see this, fix a target component $i$ and follow a branch along
which we always select a candidate corresponding to $i$.
Before each whitening step, we iteratively remove pilot observations
whose leverage exceeds a suitably chosen threshold.
By Gaussian concentration, this procedure preserves all pilot
observations from component $i$.
Moreover, the target component remains bounded after whitening at each node (this allows us to apply \citet{ivkov2022list} at each node). Also, every refinement is due to a different component $j \neq i$: The key observation is that every refinement reduces the number of surviving observations from some other component below a threshold that prevents this component from being responsible for any subsequent refinement.\footnote{We omit the technical details of this argument, which relies on
Gaussian concentration and anti-concentration.
The main idea is to ensure, by appropriately filtering the pilot
sample, that the empirical variance along any direction cannot be
explained by only a few observations. Consequently, since the
observations are whitened, every refinement must discard a large
number of observations from some component $j\neq i$.
If this component has observations both inside and far outside
the slab, its variance along the refinement direction must be
sufficiently large. Gaussian anti-concentration then implies that
only a small number of its observations can lie inside the slab.
Since subsequent refinements only discard observations, component
$j$ can never again account for a refinement. Thus, each refinement
can be charged to a distinct component other than $i$, yielding
the desired depth bound of $k-1$.}

Crucially, for every component \(i\in[k]\), the successful branch has length at most \(k-1\) refinements, i.e., at most \(k\) nodes including the root.
We therefore truncate the search tree at this depth.
Since each invocation of \cite{ivkov2022list} produces at most
$2^{\operatorname{poly}(1/\lambda_{\min})}$ candidates and
$k\le 1/\lambda_{\min}$, the entire procedure requires at most
$(d+1)^{\operatorname{poly}(1/\lambda_{\min})}$ arithmetic
operations for constant success probability, independently of
the bit complexity of the original mixture parameters.
\end{remark}

\section{The proof of \Cref{thm:gmm}}
\label{sec:improve}

Our goal is to construct a list of Gaussian distributions containing a
coarse approximation to every component. Running the crude estimate of \citet{chen2024learning} would yield an algorithm for learning well-conditioned GMMs with runtime $\approx d^{1/\lambda_{\min}^5}$. We can improve the runtime with the following warm-start result:

\begin{lemma}[Implied by \citet{kothari_better_2017}]
\label{lem:warm}
Let $\mathcal M=\sum_{i=1}^k\lambda_i\N(\mu_i,Q_i)$ satisfy
\[
 \lambda_i\ge\lambda_{\min}>0,
 \qquad \alpha I_d\preceq Q_i\preceq\beta I_d,
 \qquad 0<\alpha\le\beta.
\]
Set $h = \log(4/\lambda_{\min}^2)$.
For every $\delta\in(0,1/2)$, there is an algorithm returning a list
$\mathcal H=\{\N(\nu_j,S_j):j\in[J]\}$ such that
$\alpha I_d\preceq S_j\preceq\beta I_d$ for every $j$ and, with
probability at least $1-\delta$, for every component $i$ some $j$ satisfies
\begin{equation}\label{eq:warm-errors}
 \|\mu_i-\nu_j\|_2^2\le C\beta h,
 \qquad \|Q_i-S_j\|_F^2\le C\beta^2h^2.
\end{equation}
The list size, sample complexity, and running time satisfy
\[
 \begin{aligned}
 J&\le C (1/\lambda_{\min})^4\log(2/\lambda_{\min})\log(2/\delta),\\
 N_{\rm warm}&\le(d+1)^{Ch}\log(2/\delta),\\
 T_{\rm warm}&\le(d+1)^{Ch^2}\log(2/\delta),
 \end{aligned}
\]
where $C$ is a sufficiently large universal constant.
\end{lemma}

We make use of the well-conditionedness in the following places: 

\begin{proof}
To state the proof for completeness, we will use two known ingredients from the SoS literature, stated here for convenience. 
Let us write $f\sos g$ when $g-f$ is a sum of squares. 

\begin{proposition}
[{\cite[Theorem 5.5 and Algorithm 3]{kothari_better_2017}}]
\label{cl:decoder}
Let $x_1,...,x_n \in \R^d$
be such that there exists a subset 
$I \subset [n]$ of size $\alpha n$
that satisfies 
$\frac{1}{|I|}\sum_{a \in I} (v^\top (x_a - \mu))^{2h} \sos B^{2h} \|v\|^{2h}$ for all $v$, for some $\mu \in \R^d$.
 Then, there is an algorithm that runs in time
 $(nd)^{O(h)}$ 
and outputs estimate
$\widehat\mu_1,..., \widehat\mu_L$
with $L \leq 4/\alpha$ such that
$\min_{i \in [L]} \|\mu - \widehat \mu_i\| \leq O(B/\alpha^{1/h})$.
\end{proposition}

\begin{claim}[Gaussian moment certificates]\label{cl:popmoments}
For $X\sim\N(\mu,Q)$, $Y\sim\N(0,Q)$, and $Q\preceq\beta I_d$,
\[
 \begin{aligned}
 \E\langle v,X-\mu\rangle^{2h}
 &\sos (C\sqrt{\beta h})^{2h}\|v\|^{2h},\\
 \E\bigl(Y^\top HY-\tr(HQ)\bigr)^{2h}
 &\sos (C\beta h)^{2h}\|H\|_F^{2h},\qquad H\in\Sym_d.
 \end{aligned}
\]
\end{claim}
The first is the Gaussian moment formula; the second follows from
SOS hypercontractivity (e.g., \cite{kauers2014hypercontractive}) after independent-copy
symmetrization: for $q_A(g)=g^\top Ag-\tr A$,
$q_A(g)-q_A(g')=2u^\top Aw$, where $u,w$ are independent standard
Gaussians and $A=Q^{1/2}HQ^{1/2}$.

To invoke \Cref{cl:decoder}, we need the same type of certificate for the
observations drawn from that component.
\begin{claim}[Empirical moment certificates]\label{clm:empirical-moment-sos}
Let $W_1,\ldots,W_m$ be independent copies of a random vector
$W\in\mathbb R^p$. Suppose that, for an integer $h\ge 1$ and $B>0$,
\[
  \mathbb E\langle v,W\rangle^{2h}
  \preceq_{\mathrm{sos}} B^{2h}\|v\|^{2h}.
\]
For any $\zeta\in(0,1)$, if
$m\ge \mathbb E\|W\|^{4h}/(\zeta B^{4h})$, then with probability at least
$1-\zeta$,
\[
  \frac1m\sum_{a=1}^m\langle v,W_a\rangle^{2h}
  \preceq_{\mathrm{sos}} 2B^{2h}\|v\|^{2h}.
\]
Both certificates are in the indeterminates $v\in\mathbb R^p$.
\end{claim}

Given the above, we proceed as follows.
First, we use \Cref{cl:decoder} as a way to find the list of means. To use the algorithm, we need to specify, the observations $x_1,...,x_n$, a lower bound $\alpha$, the scale $B$ of the certificate:
\[
\frac{1}{|I|}\sum_{a \in I} (v^\top (x_a - \mu))^{2h} \sos B^{2h} \|v\|^{2h}, ~\forall v.
\]
as well as a radius containing the target center $\mu$ as required by \cite{kothari_better_2017}[Algorithm 3]. Given these, the algorithm will return a list of size $O(1/\alpha)$ with the desired property. 

We will apply the algorithm for both means and covariances:
\begin{enumerate}
    \item For means, the input vectors $X$ are GMM observations, the target mean is $\mu_i$, the useful key fraction will be $\lambda_i$, and the norm bound is $C \sqrt{\beta h}$.

    \item For covariances,
    we first perform the centering $Y = (X' - X'')/\sqrt{2}$. 
    Then the input will be $\mathrm{svec}(Y Y^\top)$, the target mean is $\mathrm{svec}(Q_i)$, the useful key fraction is $\lambda_i^2$, and the norm bound is $C \beta h$.
\end{enumerate}

Let us first collect $n$ samples $X_1,...,X_n$ as well as $n$ disjoint pairs $(X_1', X_1''),...,(X_n', X_n'')$. We will pick 
\[
n = \Theta((1+d/h)^{4h}/\lambda_{\min}^3) \approx d^{O(h)}
\]
This sample size ensures that the needed moment certificates hold for sufficiently many observations from every component. For example, we control the means, the sample complexity scales as follows: For a component $i$ and $W = X - \mu_i$, we have $\E \|W\|^{4h} = \E_{g \sim \mathcal N(0,I)}\|Q_{i}^{1/2} g\|^{4h} \leq \beta^{2g} \E\|g\|^{4h} \leq (\beta(d + 4h))^{2h}$. Hence, using $m \geq \E \|W\|^{4h}/(\zeta B^{4h})$ empirical observations, we can get the empirical inequality simultaneously for every direction, including an SOS certificate (tranferring the population certificate on the samples). 

We can now first construct the list of means. Using the chosen parameters, the list-decodable algorithm will give an error of order $O(\sqrt{\beta h})$. The only thing that is not yet controlled using the samples $X_1,...,X_n$ is a bound on the radius $R_\mu$. Let $B_\mu = C \sqrt{\beta h}$ and $R_{\mu} = 2 B_\mu\sqrt{d}$. For that draw $M = O(1/\lambda_{\min} \log(1/\lambda_{\min}))$ indices from $[n]$ independently and uniformly as anchors. Then each index $b \in [n]$, creates an anchor point $a = X_b$: For each anchor $a,$ retain $\| X_j - a\| \leq 2R_\mu$. For each such $X_j$, compute $z_j = (X_j - a)/B_\mu$ and call the \Cref{cl:decoder} with inputs $\{z_j\}$. Then we rescale back any return mean $\widehat \mu \to a + B_\mu \widehat \mu$. 

If $n_a$ is the number of points that are kept for anchor $a$, we provide to the algorithm with the fraction $\approx \lambda_{\min} n/(4n_a)$.

Note that a certified subset has average squared distance at most $dB_\mu^2$
from its center, so at least three quarters of its points are within
$R_\mu$. Each component therefore has a suitable anchor among the
$M$ choices with joint conditional probability at least $0.95$. Since $(8t)^{1/h}=O(1)$, the
resulting list $\mathcal U$ contains a mean within $C\sqrt{\beta h}$
of every $\mu_i$, and $|\mathcal U|\lesssim (1/\lambda_{\min})^2\log(1/\lambda_{\min})$.

Now, we can use a similar procedure for the covariances using the renormalization we discussed before. Note that the useful pairs occur with probability $\lambda_i^2$ and the error translates to $C \beta h$ and the list has size $|\mathcal U'| = O(1/\lambda_{\min}^2)$ matrices\footnote{Crucially, no anchoring procedure is needed here, since
the target center already satisfies the known radius bound
\[
\|\operatorname{svec}(Q_i)\|_2
=\|Q_i\|_F\leq\beta\sqrt d.
\]
Hence, we invoke \Cref{cl:decoder} once with inlier
fraction $\Omega(\lambda_{\min}^2)$ and moment scale
$B=O(\beta h)$.
Since $(1/\lambda_{\min}^2)^{1/h}=O(1)$, we obtain
a list $\mathcal U'$ of $O(1/\lambda_{\min}^2)$ matrices
such that, for every component $i$, some $S\in\mathcal U'$
satisfies
\[
\|S-Q_i\|_F\leq C\beta h.
\]}. Also, we have to argue that $\alpha I \preceq S_j \preceq \beta I$. Since by assumption $Q_i$ is well-conditioned, assume that from the list-decodable guarantee, that there is a matrix that is close to it. We can clip the eigenvalues of all matrices in the list to the interval $[\alpha,\beta]$, making them well-conditioned. Crucially, clipping does not worsen the Frobenius approximation guarantee since clipping is the Frobenius-norm projection onto the closed convex set $\{S = S^\top : \alpha I \preceq S \preceq \beta I\}$ and $Q_i$ belongs to that set.  
To see this, let $\mathcal K=\{Q = Q^\top: \alpha I\preceq Q\preceq\beta I\}$. For $M=U\operatorname{diag}(m_i)U^\top$, define
\[
S=U\operatorname{diag}(c_i)U^\top,
\qquad c_i=\min\{\beta,\max\{\alpha,m_i\}\}.
\]
$S$ is the clipping of $M$. We will show that, relative to $Q$, it holds $\|S-Q\|_F\le\|M-Q\|_F$ for every $Q\in\mathcal K$. Fix $Q\in\mathcal K$ and write $B=U^\top QU$, so that
$B_{ii}\in[\alpha,\beta]$.
Scalar clipping satisfies
\[
(m_i-B_{ii})^2
\ge (m_i-c_i)^2+(c_i-B_{ii})^2.
\]
Summing over $i$ and adding the off-diagonal terms gives
\[
\|M-Q\|_F^2
\ge \|M-S\|_F^2+\|S-Q\|_F^2.
\]
Since $S\in\mathcal K$, this proves both that $S$ is the unique
nearest point to $M$ in $\mathcal K$ and the claimed error bound

We finally output the set of guesses $\mathcal U \times \mathcal U'$.
\end{proof}

To complete the proof of \Cref{gmm}, note that the routine of \citet{kothari_better_2017} gives error $C B \alpha^{-1/h}$, where $B$ is the moment bound and $\alpha$ is the fraction of inliers. For the means, we have $\alpha = \Omega(\lambda_{\min})$ and $B= C \sqrt{\beta h}$ and so 
\[
\|\mu_i - \nu_{j(i)}\|\leq C \sqrt{\beta h} (c \lambda_{\min})^{-1/h} = O(\sqrt{\beta h})
\]
since $h = \log(4/\lambda_{\min}^2)$. Similarly, for the covariances, we have $B = C \beta h$ and $\alpha = \Omega(\lambda_{\min}^2)$ and so 
\[
\|Q_i - S_{j(i)}\|_F 
\leq C \beta h (c \lambda_{\min}^2)^{-1/h} = O(\beta h).
\]
Hence, in the application of the polynomial approximation result of \Cref{lem:gaussian-root-polynomial}, we set
\[
v_\mu^2 = O(\beta h)
\]
and 
\[
v_Q^2 = O(\beta^2 h^2)
\]
with the promise that $\alpha I_d \preceq S \preceq \beta I_d$. 
This gives a polynomial approximation guarantee of quality $\eta$ with degree $D$ that gets error
\[
\exp(\frac{\beta^2 h^2}{\alpha^2} + h) \exp(-\frac{\alpha}{\beta} D) \leq \eta
\]
which gives degree
\[
D \gtrsim (\beta/\alpha) \log(1/\eta) + (\beta/\alpha)^3 h^2\,. 
\]
Note that for constant condition number, this is of order $\log^2(1/\lambda_{\min}) + \log(1/\eta)$ as desired. We can then apply the PSD density fitting argument and get a running time of order
\[
(d+1)^{O((\beta/\alpha)^3 \log^2(1/\lambda_{\min}) + (\beta/\alpha) \log(1/\epsilon))}
\]
where we have to take $\eta \approx \epsilon^2/(h^2 (\beta/\alpha)^2)$.

\section{Experimental Evaluation}
\label{experiment}

\begin{figure}[!ht]
    \centering
    \includegraphics[width=1\linewidth]{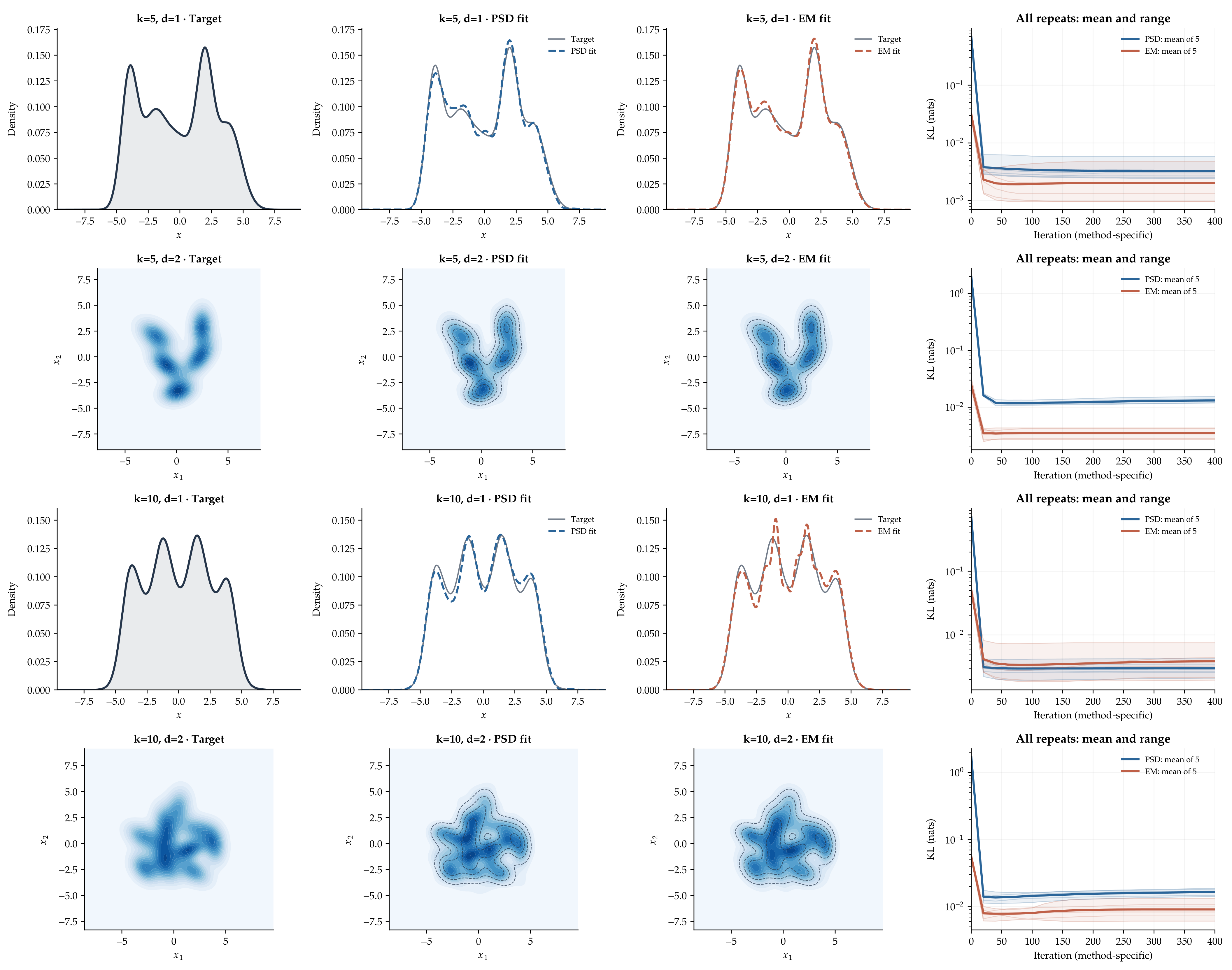}
    \caption{PSD density fitting and EM on synthetic Gaussian mixtures}
    \label{fig:1}
\end{figure}

In this section, we run some numerical simulations of our algorithm and compare the performance of our density estimator with the EM algorithm. The first experiment is presented in \Cref{fig:1}: we plot 4 GMMs, two in dimension 1 and two in dimension 2 with $k \in \{5,10\}$. The second column shows the performance of our method while the third column shows the EM performance. Finally, the last column estimates the KL divergence using MCMC sampling across training.

\paragraph{Simulation Details} 
For each pair $(k,d)$, we hold the target distribution $\mathcal M$ fixed (see first column of \Cref{fig:1}) and
perform five independent repetitions with fresh observations and
random seeds. Each repetition uses three independent sample batches:
$2{,}000$ samples for finding the crude estimates, $4{,}000$ samples for likelihood fitting,
and $20{,}000$ evaluation points. The learners do not receive
component labels or the true component means, covariances, or
weights. We note that in the 2nd and 3rd figure, we plot the PSD and EM densities that we got from the first run for visualization.

\noindent\emph{\textbf{Crude Estimation}}  We first constructs Gaussian references
\[
    h_j=\mathcal{N}(\nu_j,S_j),
    \qquad j\in[J],
\]
using the warm-start samples and the known parameter bounds. We decided to work in low dimensions in simulate this algorithm easily. The reference means will belong to a cover with precision $\sqrt{\beta}$ and the directions of the means are given by the eigenvectors of the empirical second moment matrix.
All references use the midpoint covariance
$
    S_j=0.95I_d.
$
The resulting list contains $J=9$ references in one dimension and
$J=145$ references in two dimensions.

\noindent\emph{\textbf{Likelihood Fitting}} For each reference, write $S_j=L_jL_j^{\mathsf T}$ and define
$
    z_j(x)=L_j^{-1}(x-\nu_j).
$
We use normalized multivariate Hermite features of total degree
at most $D=4$ (fixing the degree determines the accuracy we can hope for):
\[
    v_j(x)
    =
    \left(
        \prod_{\ell=1}^{d}
        \frac{\mathrm{He}_{a_\ell}(z_{j,\ell}(x))}
             {\sqrt{a_\ell!}}
    \right)_{a\in\mathbb{N}_0^d:\,|a|\leq D},
\]
where $\mathrm{He}_r$ is the probabilists' Hermite polynomial. The feature dimension is
$
    m=\binom{d+D}{D},
$
so $m=5$ for $d=1$ and $m=15$ for $d=2$.
For example, for $d=1$ and $D=4$, we have $v_j(z_j(x)) = (1, z, \frac{z^2-1}{\sqrt{2}}, \frac{z^3 - 3z}{\sqrt{6}},\frac{z^4 - 6z^2+3}{\sqrt{24}})^\top$.
The optimization variables are matrices
\[
    A_j\succeq 0,
    \qquad
    \sum_{j=1}^{J}\operatorname{tr}(A_j)=1.
\]
and we will fit the density
\[
    q_A(x)
    =
    (1-2\gamma)r_A(x)
    +\gamma h_A(x)
    +\gamma b(x),
    \qquad
    \gamma=0.002.
\]
as per \Cref{alg:psd-gmm}. Note that for $d=1$, the matrices are $5 \times 5$. We then minimize
\[
    \widehat F(A)
    =
    -\frac{1}{n}\sum_{s=1}^{n}
    \log\!\left(\frac{q_A(X_s)}{b(X_s)}\right),
    \qquad n=4{,}000,
\]
using the second data batch. We initialize $A_j=I_N/(JN)$ and perform $400$ full-batch
projected-gradient steps.
The projection diagonalizes the matrix blocks and projects
all their eigenvalues jointly onto the probability simplex.
This enforces positive semidefiniteness and the single
total-trace constraint.

The returned model is the final iterate. We note that because the degree is fixed in advance, the KL curve that we observe quickly drops and the stabilizes without going to 0 (which is explained by our theory).

EM receives the true number of components $k$ and the same
$4{,}000$ fitting samples as the PSD method.
It fits full covariance matrices using covariance regularization
$10^{-6}$ and five $k$-means++/Lloyd initializations.
Each restart has a maximum of $400$ EM iterations and convergence
tolerance $10^{-6}$. We select the restart with the largest
final training log likelihood and plot its trajectory (this is also plotted in the 3rd column).

\noindent\emph{\textbf{Held-out evaluation}}
At recorded checkpoints, we estimate the KL divergence between $\mathcal M$ and the associated density $q$ obtained at that checkpoint
using the third batch of samples $Z_1,...,Z_m$, where $m=20{,}000$ and 
\[
    \widehat{\mathrm{KL}}(\mathcal M \parallel q)
    =
    \frac{1}{m}\sum_{s=1}^{m}
    \left[
        \log \mathcal M(Z_s)-\log q(Z_s)
    \right].
\]
Within each repetition, both methods and all their checkpoints
use the same evaluation batch. We observe that EM performs better in terms of empirical KL in 3 out of 4 experiments.

\begin{figure}[!ht]
    \centering
    \includegraphics[width=1\linewidth]{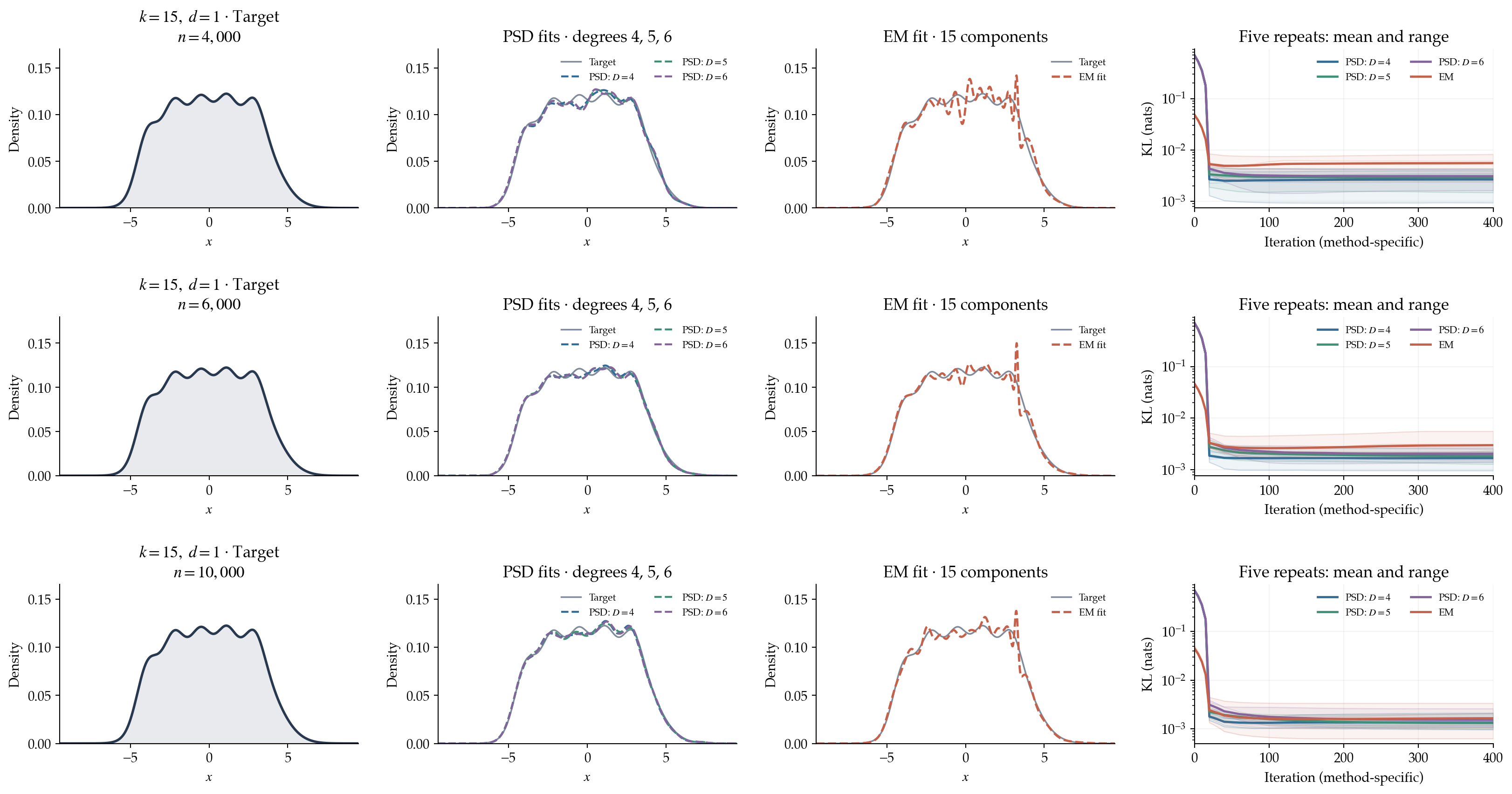}
    \caption{PSD and EM fitting for different sample sizes.}
    \label{fig:2}
\end{figure}

\paragraph{Single-dimensional experiment} 
We also provide a second experiment where we fix the instance with $d=1$ and $k=15$ and change the training samples $n = 4000, 6000, 10000$ and the degree of the polynomial approximation $D = 4,5,6$. We again plot in \Cref{fig:2} the target density in the first column (each row has a different sample size), the fitted PSD densities in the second column (for all degrees), the EM fit in the third column and the mean and range of the (estimated) KL divergence across training for the methods. We repeat this experiment 5 times for row, in the 2nd and 3rd figure, we simply plot the first run.

\end{document}